\PassOptionsToPackage{table,dvipsnames}{xcolor}
\PassOptionsToPackage{hyphens}{url}
\documentclass[10pt,letterpaper]{grip}
\usepackage[T1]{fontenc}
\usepackage{mathpazo}
\usepackage{amsmath,amssymb}
\usepackage{adjustbox}
\usepackage{wrapfig}
\usepackage[numbers,sort&compress]{natbib}
\usepackage{multirow,makecell,pifont}
\usepackage{xspace}
\usepackage{fontawesome5}
\usepackage[font=footnotesize,skip=3pt,subrefformat=parens]{subcaption}
\usepackage[shortlabels,inline]{enumitem}
\usepackage{titletoc}
\providecommand{\checkme}[1]{{\color{red}#1}}
\usepackage{multirow}
\usepackage{colortbl}
\definecolor{tableblue}{RGB}{235, 245, 252}
\definecolor{tablegray}{RGB}{242, 243, 245}
\newcommand{\up}[1]{\textcolor{ForestGreen}{\footnotesize\textbf{$+$#1}}}
\newcommand{\dn}[1]{\textcolor{BrickRed}{\footnotesize\textbf{$-$#1}}}

\usepackage{stfloats}

\providecommand{\cmark}{\ding{51}}
\providecommand{\xmark}{\ding{55}}

\makeatletter
\DeclareRobustCommand\onedot{\futurelet\@let@token\@onedot}
\def\@onedot{\ifx\@let@token.\else.\null\fi\xspace}
\def\eg{\emph{e.g}\onedot} 
\def\ie{\emph{i.e}\onedot} 
 
\def\vs{\emph{vs}\onedot} 

\makeatother
\AtEndPreamble{%
  \usepackage[capitalize]{cleveref}%
  \crefname{section}{Sec.}{Secs.}\Crefname{section}{Section}{Sections}%
  \crefname{table}{Tab.}{Tabs.}\Crefname{table}{Table}{Tables}}
\tcbuselibrary{skins}
\newtcolorbox{takeawaybox}[1]{enhanced,colback=youtuLightBlue,colframe=youtuText,boxrule=0.7pt,arc=4pt,
  left=6pt,right=6pt,top=5pt,bottom=2pt,before skip=9pt,after skip=4pt,after app={\noindent\ignorespacesafterend},fontupper=\bfseries,
  title={#1},fonttitle=\bfseries\footnotesize,coltitle=white,
  attach boxed title to top left={xshift=8pt,yshift*=-\tcboxedtitleheight/2},
  boxed title style={colback=youtuText,colframe=youtuText,arc=2pt,boxrule=0pt,top=0.5pt,bottom=0.5pt,left=3pt,right=3pt}}
\setlist[itemize]{noitemsep,leftmargin=*,topsep=0em}
\setlist[enumerate]{noitemsep,leftmargin=*,topsep=0em}

\newcommand{\thetitle}{From Foresight to Insight: Grounding Robotic Manipulation in Physical Dynamics}
\title{From Foresight to Insight:\\Grounding Robotic Manipulation in Physical Dynamics}
\author{%
Zican Hu\textsuperscript{1$\ast$}\quad
Jinmei Liu\textsuperscript{1$\ast$}\quad
Xuyang Hu\textsuperscript{2}\quad
Xinyi Xie\textsuperscript{1}\quad
Zhimin Gao\textsuperscript{3}\quad
Linjie Li\textsuperscript{4}\quad
Zhiqiang Tao\textsuperscript{3}\\
Zhenhong Sun\textsuperscript{5}\quad
Hongbo Liu\textsuperscript{6}\quad
Xiaozhe Li\textsuperscript{6}\quad
Wei Liu\textsuperscript{7}\quad
Weibo Gu\textsuperscript{7}\quad
Xing Sun\textsuperscript{7}\quad
Zhi Wang\textsuperscript{1}}
\affiliation{%
\textsuperscript{1}Nanjing University\qquad
\textsuperscript{2}Shanghai AI Laboratory\qquad
\textsuperscript{3}Rochester Institute of Technology\qquad
\textsuperscript{4}University of Washington\\
\textsuperscript{5}Australian National University\qquad
\textsuperscript{6}Tongji University\qquad
\textsuperscript{7}Tencent\qquad
\textsuperscript{$\ast$}Equal contribution}
\gdef\metadatalist{%
  \metadataformat[\raisebox{-0.1em}{\includegraphics[height=1em]{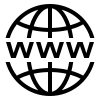}} Project]{\url{https://huzican.github.io/GRIP-Project-Page/}}\par
  \metadataformat[{\color{youtuText}\faEnvelope[regular]} Contact]{\texttt{\{zicanhu,\,jmliu\}@smail.nju.edu.cn}, \texttt{zhiwang@nju.edu.cn}}}

\begin{document}
\begin{abstract}
World Action Models (WAMs) learn to act by predicting how scenes evolve, yet what this prediction contributes to action learning remains unclear. 
% Our diagnosis reveals that removing future prediction barely affects in-domain performance but substantially degrades out-of-domain generalization. Yet even full WAMs struggle with precise object placement and gripper contact, pointing to a need for prediction targets that make manipulation-relevant physical relationships explicit.
% diagnosis不能直接引入 GRIP,只能说明 “motivates revisiting what prediction teaches the policy”,然后由 “standard onboard-image targets leave manipulation-relevant structure implicit” 来引入GRIP的设计
Our diagnosis shows that removing future modeling barely affects in-domain performance but substantially degrades out-of-domain generalization. This motivates revisiting what prediction teaches the policy, as standard onboard-view targets leave manipulation-relevant structure implicit. 
% Motivated by these findings, we propose \textbf{GRIP} (\textbf{G}rounding \textbf{R}obotic Man\textbf{I}pulation in \textbf{P}hysical Dynamics), a general framework that turns visual \emph{foresight} into physical \emph{insight}.
\textbf{GRIP} (\textbf{G}rounding \textbf{R}obotic Man\textbf{I}pulation in \textbf{P}hysical Dynamics) is a general framework that turns visual foresight into physical insight through explicit, manipulation-relevant future-prediction supervision.  
% GRIP replaces onboard-view targets with synchronized global-view futures rendered from simulation, bringing the robot and workspace into a common view. Task-object annotations and whole-arm kinematics then make task-relevant spatial relationships and motion--action coordination explicit, while ROI-weighted prediction emphasizes the relevant object and arm regions.
GRIP decouples future-prediction targets from policy observations: from unchanged onboard inputs, the policy learns to predict synchronized global-view futures augmented with task-object annotations and whole-arm kinematics. These targets make task-relevant entities, spatial relationships, and motion-action coordination explicit. 
It further emphasizes object and arm regions in the prediction loss, focusing supervision on manipulation-relevant interactions.
% As a supervision-level design, GRIP is compatible with WAMs using different prediction--action coupling schemes and supports transfer from simulation to real robots.
% 这里的“supervision-level”有点奇怪，有种自定义的感觉
% “Supervision level”原本想表达的应该是：GRIP 修改未来预测的目标和损失权重，保留原有的视频—动作耦合方式？
% 但这个说法太抽象，而且不能单独解释后面的所有性质
GRIP preserves each WAM’s video-action coupling, accommodating different WAM architectures. The policy continues to act from onboard observations, requiring no additional sensing or annotations at sim-to-real deployment.
Across three representative WAMs, GRIP improves clean-to-randomized success on RoboTwin~2.0 by up to \textbf{11.25 points}, with gains on LIBERO-PRO concentrated on scene perturbations.
In real-robot experiments, GRIP improves average success by \textbf{31.25 points}.
\end{abstract}

\maketitle
% Single-column copy for arxiv_opensrc.tex. Text is identical to sec/1_introduction_v1.tex; only the placement of
% half-width floats differs (wrapped beside the text). Re-sync this file if sec/1_introduction_v1.tex changes.
\section{Introduction} \label{sec:intro}

% \begin{figure*}[t]
%     \centering
%     \includegraphics[width=\textwidth]{Figs/intro.pdf}
%     \caption{\textbf{Comparison between standard WAM supervision and GRIP.} \textbf{(a)} Standard WAMs predict local-view futures from head and wrist cameras, leaving task relevance, whole-arm pose, obstacle clearance, and contact states implicit.
%     \textbf{(b)} \textbf{GRIP} grounds future prediction in a global view, making global scene context, motion-action coordination, and task-relevant spatial relationships explicit over time.}
%     \label{fig:intro}
% \end{figure*}

% World models build on the idea that intelligent behavior benefits from anticipating the consequences of actions~\citep{craik1943nature}. For example, a driver reversing into a parking space must anticipate where the whole car will be relative to the curb and neighboring vehicles, even though the mirrors and rear camera show only part of it. World Action Models (WAMs) apply this idea by using future visual prediction to support action learning~\citep{bi2025motus,li2026lingbotva,yuan2026fastwam,ye2026dreamzero,kim2026cosmos}. However, visual plausibility does not guarantee the physical accuracy required for manipulation: predicted futures can still misrepresent gripper configurations and interaction geometry~\citep{zhao2026whatlimits,jiang2026robowmbench}.

% 第一段讲WAM的背景和发展，讲future prediction能帮助学习，但是“what this prediction contributes to action learning remains unclear”；最后一句为过渡和引入问题的语句
\begin{wrapfigure}{r}{0.5\textwidth}
\vspace{-10pt}
    \centering
    \includegraphics[width=0.5\textwidth]{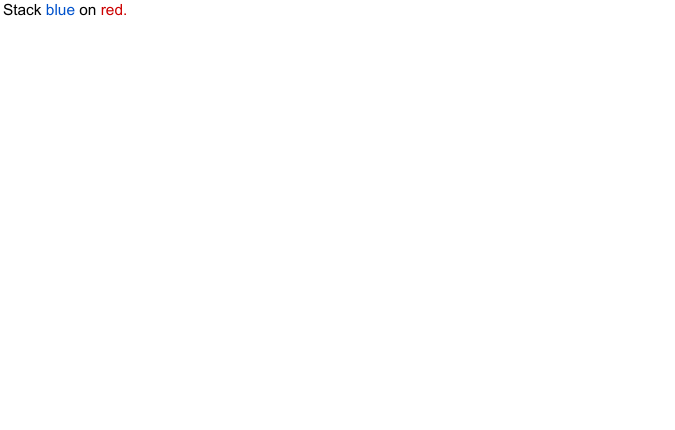}
    \caption{\textbf{Standard WAM supervision \vs GRIP.} 
    \textbf{(a)} Standard WAMs predict onboard-view futures, leaving whole-arm motion and task-relevant spatial relationships implicit. \textbf{(b)} GRIP predicts grounded global-view futures that make them explicit.
    }
    \label{fig:intro}
\vspace{-8pt}
\end{wrapfigure}
World models build on the idea that intelligent behavior benefits from anticipating the consequences of actions~\citep{craik1943nature}.
For example, when reversing into a parking space, a driver must anticipate how steering and backward motion will change the car's position and orientation relative to the curb and nearby vehicles.
World Action Models (WAMs) apply this idea to robotic manipulation by coupling future visual prediction with action generation~\citep{bi2025motus,li2026lingbotva,yuan2026fastwam,ye2026dreamzero,kim2026cosmos}.
Recent studies suggest that future prediction can benefit action learning even when used only during training.
Fast-WAM~\citep{yuan2026fastwam} retains video co-training without generating futures at inference, while training-only auxiliary prediction also improves a VLA policy~\citep{cui2026what}.
These developments highlight the potential of future prediction, yet what this prediction contributes to action learning remains unclear.

% Recent studies suggest that future prediction can benefit action learning even when used only during training. Fast-WAM retains video co-training without generating futures at inference, while training-only auxiliary prediction also improves a VLA policy~\citep{yuan2026fastwam,cui2026what}. These findings motivate us to examine the contribution of future modeling to action learning in WAMs. Through a controlled diagnosis of Motus and LingBot-VA, we find that removing future modeling leaves in-domain (ID) success almost unchanged but reduces out-of-domain (OOD) success by $54\%$ and $63\%$ in relative terms, respectively (\cref{sec:prestudy}). While future modeling substantially improves OOD performance, the full WAMs still exhibit failures involving precise object alignment and contact. These observations motivate examining what physical information future-prediction supervision conveys and whether it can better support OOD generalization.

% 第二段引入我们的diagnosis，建立 OOD 泛化价值，引出“预测教会策略什么”；最后一句为过渡和引入问题的语句
To examine this contribution, we conduct a controlled diagnosis of Motus~\citep{bi2025motus} and LingBot-VA~\citep{li2026lingbotva}, comparing each full WAM with an action-only variant that disables future modeling (\cref{sec:prestudy}).
We find that removing future modeling leaves in-domain (ID) success almost unchanged but reduces out-of-domain (OOD) success by $54\%$ and $63\%$ in relative terms, respectively.
This contrast highlights the value of future modeling for generalization under distribution shift.
Even with future modeling, however, the full WAMs still exhibit failures involving precise object alignment and contact~\citep{zhao2026whatlimits,jiang2026robowmbench}.
Together, these observations motivate revisiting what prediction teaches the policy: \textit{what physical information should future-prediction supervision convey to better support OOD generalization?}

Future prediction provides a learning signal for action generation, but standard visual supervision is still limited.
% WAMs typically predict future head and wrist views (\cref{fig:intro}a), which cover only part of the robot and workspace, so whole-arm configurations and object-target relationships may not be fully captured in the predicted future~\citep{chen2026mvgwam}. Moreover, conventional image prediction does not explicitly identify task-relevant objects or encode the correspondence between end-effector actions and whole-arm motion~\citep{xu2026rgf,hu2026tracewam}. Visually plausible futures can still misrepresent the gripper configurations and interaction geometry required for successful manipulation~\citep{zhao2026whatlimits,jiang2026robowmbench}.
First, \emph{the prediction targets} leave manipulation-relevant structure implicit~\citep{ma2026geosemwam}.
Onboard views (\cref{fig:intro}a) only partially capture whole-arm configurations and object--target relationships~\citep{chen2026mvgwam}, while RGB prediction leaves task entities and motion--action correspondence implicit~\citep{xu2026rgf,hu2026tracewam}.
Even visually plausible futures can misrepresent gripper configurations and interaction geometry~\citep{zhao2026whatlimits,jiang2026robowmbench}.
% The prediction loss also weights all spatial locations equally. Since the background occupies most of each frame, its numerous spatial locations can collectively dominate the loss, leaving the arms and manipulated objects with a smaller share of the training signal~\citep{ji2026dcwam}.
Second, \emph{the prediction loss} weights all spatial locations equally.
The extensive background can therefore dominate the loss, leaving arms and objects with a smaller share of supervision despite their importance for motion and contact~\citep{ji2026dcwam}.
% These limitations motivate reconsidering both \emph{what} is predicted and \emph{where} supervision is emphasized: future targets should make task-relevant entities, spatial relationships, and whole-arm motion explicit, with greater emphasis on the regions where interactions unfold.
These limitations motivate reconsidering future-prediction supervision of (i) \textbf{what is predicted}: future targets should make task-relevant entities, spatial relationships, and whole-arm motion explicit; and (ii) \textbf{where supervision is emphasized}: the prediction loss should assign greater weight to regions where interactions unfold.
Such targets need not match the policy's onboard observations at deployment, but can instead be constructed using privileged views and physical information available during training~\citep{vapnik2009lupi,pinto2018asymmetric}.

To provide this supervision, we propose \textbf{GRIP} (\textbf{G}rounding \textbf{R}obotic Man\textbf{I}pulation in \textbf{P}hysical Dynamics), a framework that turns visual \emph{foresight} into physical \emph{insight}.
GRIP retains the policy's onboard observations while replacing future onboard-view targets with synchronized global-view futures constructed from simulation, thereby decoupling prediction targets from policy observations (\cref{fig:intro}b).
To ground these futures in manipulation, GRIP incorporates task-object annotations and whole-arm kinematics, making task-relevant spatial relationships and motion-action coordination explicit.
It further emphasizes the corresponding object and arm regions in the prediction loss, focusing supervision on manipulation-relevant dynamics.
GRIP preserves each WAM's video-action coupling, accommodating different WAM architectures.
The policy continues to act from onboard observations, requiring no global-view camera or grounding annotations at inference.

Across Motus~\citep{bi2025motus}, LingBot-VA~\citep{li2026lingbotva}, and Fast-WAM~\citep{yuan2026fastwam}, GRIP improves average clean-to-randomized success on RoboTwin~2.0~\citep{chen2025robotwin} by $5.00$ to $11.25$ percentage points, while changing in-domain success by at most $2.60$ points.
On LIBERO-PRO~\citep{zhou2025liberopro}, gains concentrate on position, environment, and object perturbations, with little change under semantic perturbations.
GRIP also improves Fast-WAM without test-time future generation and raises average success on a dual-arm real robot by $31.25$ points across four tasks.
Task-type ablations further show how different grounding components benefit different manipulation demands.
In summary, our main contributions are threefold:
\begin{itemize}
    \item \textbf{Diagnosis.} We conduct a controlled diagnosis of future modeling in WAMs, revealing its contribution to OOD generalization despite limited impact on ID performance.
    
    \item \textbf{Method.} We introduce GRIP, which decouples prediction targets from policy observations and combines physically grounded global-view futures with focused supervision on manipulation-relevant regions.
    
    \item \textbf{Evidence.} We demonstrate OOD generalization gains across three WAM families and on a real robot, with task-type analyses revealing how different grounding components benefit distinct manipulation demands.
\end{itemize}

\section{Related Work} \label{sec:related_work}
\noindent\textbf{World Action Models.}
WAMs couple future prediction with action generation.
Early video-based policies recover actions from predicted visual trajectories via inverse dynamics~\citep{du2023learning}, whereas joint architectures model video and actions~\citep{bi2025motus,kim2026cosmos}.
Subsequent joint models explore temporal structure through autoregressive video-action generation in DreamZero~\citep{ye2026dreamzero} and causal modeling of observation history in LingBot-VA~\citep{li2026lingbotva}.
For efficient inference, Fast-WAM bypasses test-time future prediction while retaining video co-training~\citep{yuan2026fastwam}, and Simple-WAM predicts the future in one pass without iterative video denoising~\citep{zhou2026makesworldactionmodels}.
These works mainly vary how future prediction couples with action generation, while GRIP keeps this coupling fixed and changes what is predicted and where prediction is emphasized.

% \noindent\textbf{World Action Models.}
% WAMs couple future prediction with action generation.
% Early video-based policies recover actions from predicted visual trajectories through inverse dynamics~\citep{du2023learning}, whereas joint architectures model video and actions together~\citep{bi2025motus,kim2026cosmos}.
% Subsequent designs explore temporal structure, through autoregressive video-action generation in DreamZero~\citep{ye2026dreamzero} and causal modeling of observation history in LingBot-VA~\citep{li2026lingbotva}, as well as inference efficiency: Fast-WAM bypasses test-time future prediction while retaining video co-training~\citep{yuan2026fastwam}, and Simple-WAM predicts the future in a single pass without iterative video denoising~\citep{zhou2026makesworldactionmodels}.
% These works mainly vary how future prediction is coupled with action generation, whereas GRIP keeps this coupling fixed and changes what is predicted and where prediction is emphasized.

\noindent\textbf{Predictive Supervision and Physical Grounding.}
Auxiliary objectives have long been used to shape representations for control~\citep{jaderberg2017auxiliary}, but the role of predictive supervision in WAM action learning remains unclear.
Existing studies report limited transfer from familiar-task modeling, improved transfer from unseen-task video supervision, and limitations in spatial reasoning, contact prediction, and physical consistency~\citep{cui2026what,cen2026worldbridge,jiang2026robowmbench}.
Beyond WAMs, prior work explores unified visual understanding and generation~\citep{zhou2025transfusion}, semantic and geometric correspondence~\citep{tang2023emergent}, and spatial grounding~\citep{chen2024spatialvlm,cheng2024spatialrgpt,yang2023set}.
In robot learning, multi-view representations, 3D spatial reasoning, affordances, and task-specific perceptual guidance support policy learning~\citep{sermanet2018tcn,qu2025spatialvla,zhang2026gam,yu2026affordancevla,zhang20263}, while kinematic and motion-derived representations inform embodied world modeling~\citep{xu2026kinema4d,kim2026rofacto,song2026kineworld}.
Within WAMs, physical grounding has been explored through semantic and geometric targets~\citep{yu2026maskwam,ma2026geosemwam}, spatial relationships and 3D motion modeling~\citep{xu2026rgf,jiang2026wsa1,park2026pointwam,hu2026tracewam}, object-centric affordances~\citep{you2026affordancewam}, interaction-focused supervision~\citep{ji2026dcwam}, and action-grounded representation alignment~\citep{qiu2026agra}.
% In contrast, GRIP revisits the prediction target itself, using privileged global views available only during training to make whole-arm motion and task-relevant spatial relationships explicit, while assigning greater weights to the corresponding regions in the prediction loss.
In contrast, GRIP uses privileged global views available only during training to make whole-arm motion and task-relevant spatial relationships explicit in future targets, while emphasizing corresponding regions in the prediction loss.

\section{Diagnosing Future Modeling in WAMs: Fitting or Generalization?} \label{sec:prestudy}

\begin{figure*}[t]
    \centering
    \includegraphics[width=\textwidth]{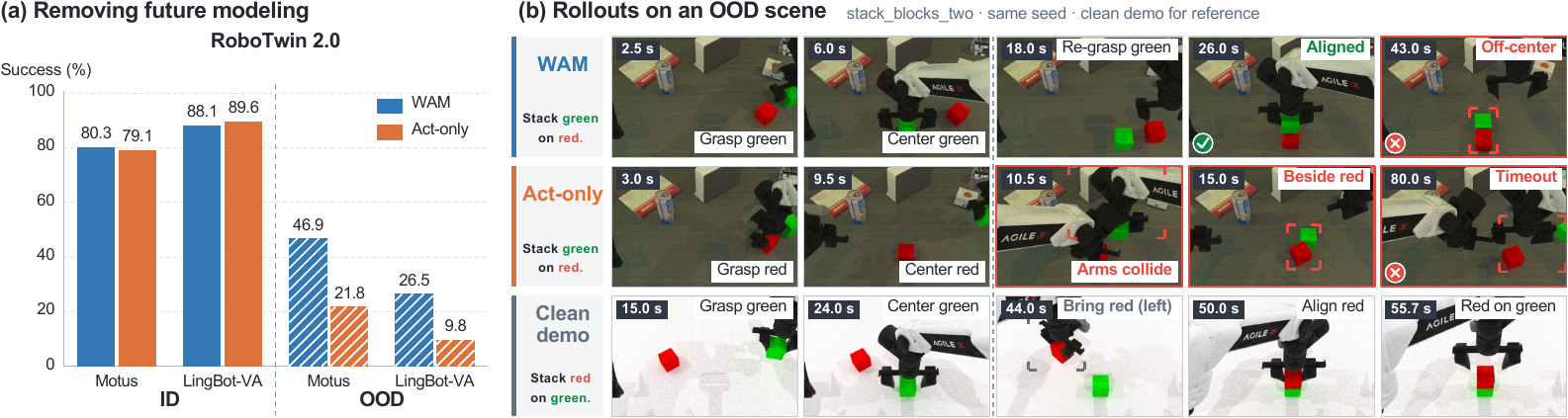}
    \caption{\textbf{Diagnosing the role of future modeling.}
    \textbf{(a)} Success rates (\%) of two WAMs and their action-only variants on RoboTwin~2.0. Models are trained on randomized (ID) or clean (OOD) data and evaluated on the same randomized episodes.
    \textbf{(b)} Rollouts on a randomized \texttt{stack\_blocks\_two} episode by the WAM (top) and its action-only variant (middle), both trained on clean data, and a clean training demonstration (bottom, for the reverse instruction ``stack red on green''). The WAM aligns the green block over the red one but releases it off-center, whereas the action-only policy collides its two arms and places the green block beside the red one. Red borders mark failures.}
    \label{fig:pre_study}
\end{figure*}

WAMs couple future prediction with action generation based on the hypothesis that modeling scene evolution benefits robotic control. Yet how future modeling contributes to policy learning remains unclear.
To investigate its role, we compare existing WAMs with action-only variants that retain the action objective and model structure, but remove future-prediction supervision and replace future-video tokens with Gaussian noise, under both in-domain and out-of-domain settings.
Using two WAMs with different video-action coupling schemes allows us to examine whether the contribution of future modeling persists across architectures. The ID/OOD comparison further distinguishes its role in in-domain fitting from its role in generalization under scene shifts.
We first formalize the WAM setting (\cref{sec:prelim}) and describe the diagnostic protocol (\cref{sec:protocol}), before presenting our findings (\cref{sec:observations}).

\subsection{Preliminaries} \label{sec:prelim}
\noindent\textbf{Problem setup and training objective.}
We consider language-conditioned robotic manipulation. At each time step $t$, the policy takes a context $c_t=(o_t,\ell,s_t)$, comprising onboard camera views $o_t$ (\eg, head and wrist cameras), a language instruction $\ell$, and robot state $s_t$, and predicts an $H$-step action chunk $a_{t:t+H-1}$.
Both robot states and actions are represented in end-effector (EEF) space, with each arm described by its position $p$, orientation quaternion $q$, and gripper opening $g$, concatenated as $[p,q,g]$ across arms. This embodiment-agnostic representation accommodates different robot kinematics.

In addition to action generation, WAMs predict future observations $x_{t+1:t+K}$~\citep{bi2025motus,li2026lingbotva,yuan2026fastwam,ye2026dreamzero,kim2026cosmos}. Representative architectures encode future videos into the VAE latent space $z=\mathcal{E}(x)$ of a pretrained video diffusion model and couple video and action experts through attention in a Mixture-of-Transformers (MoT) architecture~\citep{liang2024mot}.
Both experts are trained with flow matching~\citep{lipman2023flow,liu2023flow}: given a clean target $y\in\{z_{t+1:t+K},a_{t:t+H-1}\}$, Gaussian noise $\epsilon\sim\mathcal{N}(0,I)$, and a time $\tau\in[0,1]$, the network takes $y^{\tau}=(1-\tau)\,y+\tau\,\epsilon$ and regresses the velocity $v=\epsilon-y$:
\begin{equation}
\begin{aligned}
\mathcal{L}_{\text{act}} &= \mathbb{E}\big[\|\hat
v_{\theta}(a^{\tau}_{t:t+H-1},\tau \mid c_t)-(\epsilon-a_{t:t+H-1})\|^2\big],\\
\mathcal{L}_{\text{fut}} &= \mathbb{E}\big[\|\hat
v_{\theta}(z^{\tau}_{t+1:t+K},\tau \mid c_t)-(\epsilon-z_{t+1:t+K})\|^2\big],
\end{aligned}
\label{eq:fm}
\end{equation}
where the conditioning and timestep sampling vary across architectures. The overall objective is
\begin{equation}
\mathcal{L} = \mathcal{L}_{\text{act}} + \lambda\,\mathcal{L}_{\text{fut}},
\label{eq:wam}
\end{equation}
with $\lambda$ balancing the action and future-prediction losses.

\subsection{Diagnostic Protocol} \label{sec:protocol}
\noindent\textbf{Action-only variants.}
% To examine the role of future prediction across different video-action coupling schemes, we study two representative WAMs.
We study two representative WAMs with different video-action coupling schemes.
\textbf{Motus}~\citep{bi2025motus} is a \emph{joint} model that denoises future video and actions together through shared attention, with independent noise levels per modality.
\textbf{LingBot-VA}~\citep{li2026lingbotva} is an autoregressive \emph{inverse-dynamics} model that generates future frames and then infers actions from them.
For each model, we construct an \emph{action-only} variant by setting $\lambda=0$ in \cref{eq:wam} and replacing future-video tokens with Gaussian noise during both training and inference.
This removes future-prediction supervision and prevents action generation from using predicted future content, while preserving the architecture and action objective.

\noindent\textbf{Training and evaluation setup.}
We conduct the study on RoboTwin~2.0~\citep{chen2025robotwin}, which comprises $50$ manipulation tasks. All models are evaluated on the same $100$ held-out randomized episodes per task, covering variations in clutter, textures, lighting, and table height.
The two settings differ only in the $500$ training episodes per task:
\emph{ID} training uses randomized episodes matching the evaluation distribution, whereas \emph{OOD} training uses clean episodes, exposing models to these variations only at test time.

\subsection{Observations} \label{sec:observations}

\begin{takeawaybox}{Observation 1}Future-Video Modeling Matters More for Generalization.\end{takeawaybox}
As shown in \cref{fig:pre_study}(a), removing future modeling barely changes ID success ($-1.2$ points for Motus and $+1.5$ for LingBot-VA), but sharply reduces OOD success, by $25.1$ points ($46.9\rightarrow21.8$) and $16.7$ points ($26.5\rightarrow9.8$), i.e., relative drops of $54\%$ and $63\%$.
Thus, future modeling contributes little to in-domain fitting but substantially to generalization under distribution shift.

% As shown in \cref{fig:pre_study}(a), the action-only variants perform comparably to the full models in the ID setting ($79.1$ \vs $80.3$ for Motus and $89.6$ \vs $88.1$ for LingBot-VA).
% In the OOD setting, their success rates fall to $21.8$ and $9.8$, compared with $46.9$ and $26.5$ for the full models, corresponding to relative drops of $54\%$ and $63\%$.
% These results indicate that future-video modeling has little impact on in-domain performance but plays a substantially greater role in generalization under distribution shifts.

% \noindent\textbf{Observation 1: Future Prediction Matters Little In Domain but Substantially Out of Domain.}
% As shown in \cref{fig:pre_study}(a), the action-only variants perform on par with the full models in the ID setting ($79.1$ \vs $80.3$ for Motus and $89.6$ \vs $88.1$ for LingBot-VA), but fall far behind in the OOD setting, dropping from $46.9$ to $21.8$ and from $26.5$ to $9.8$, \ie, by $54\%$ and $63\%$ in relative terms.
% Thus, the action objective alone suffices to fit the training distribution, and the contribution of future prediction emerges only under distribution shifts.

% \noindent\textbf{Observation 2: Future Prediction Supports Adaptation Beyond Demonstration Motions.}
\begin{takeawaybox}{Observation 2}Future Modeling Helps Policies Adapt Beyond Demonstrated Motions.\end{takeawaybox}
\Cref{fig:pre_study}(b) shows an OOD episode with the instruction ``stack green on red'', whose reverse appears in the clean training data.
The two tasks share the same motion structure but swap the block roles, so success requires anticipating how the familiar motions should unfold.
The WAM adapts accordingly, bringing the green block over the red one with its right arm.
In contrast, the action-only policy centers the red block but then repeats the demonstrated left-arm motion, intruding into the right arm's workspace; the arms collide, and the green block lands beside the red one.
This contrast suggests that, without future modeling, the policy tends to fall back on demonstrated motion patterns, whereas future modeling helps it adapt to the current instruction.

\begin{takeawaybox}{Observation 3}A Substantial Generalization Gap Remains Even with Future Modeling.\end{takeawaybox}
Even with future modeling, OOD success remains $33.4$ and $61.6$ points below ID success for Motus and LingBot-VA, respectively.
In the rollouts we examine, many remaining failures occur in fine-grained physical interactions, such as off-target placement (\eg, the off-center release in \cref{fig:pre_study}b), missed gripper contact, and collisions with surrounding objects. 
These interactions depend on the relative configuration of the arms, objects, and surroundings, which standard supervision leaves underemphasized: onboard views capture only part of the arms and the vicinity of the grippers (\cref{fig:intro}a), and a spatially uniform loss falls mostly on the background, since these elements occupy only a small part of each frame.
This raises the question of whether the benefit of future modeling can be strengthened by revisiting \emph{what} is predicted and \emph{where} prediction is emphasized, which motivates GRIP (\cref{sec:method}) and is examined in \cref{sec:ablation}.

\section{GRIP: Grounding Robotic Manipulation in Physical Dynamics} \label{sec:method}

\begin{figure*}[t]
  \centering
  \includegraphics[width=\textwidth]{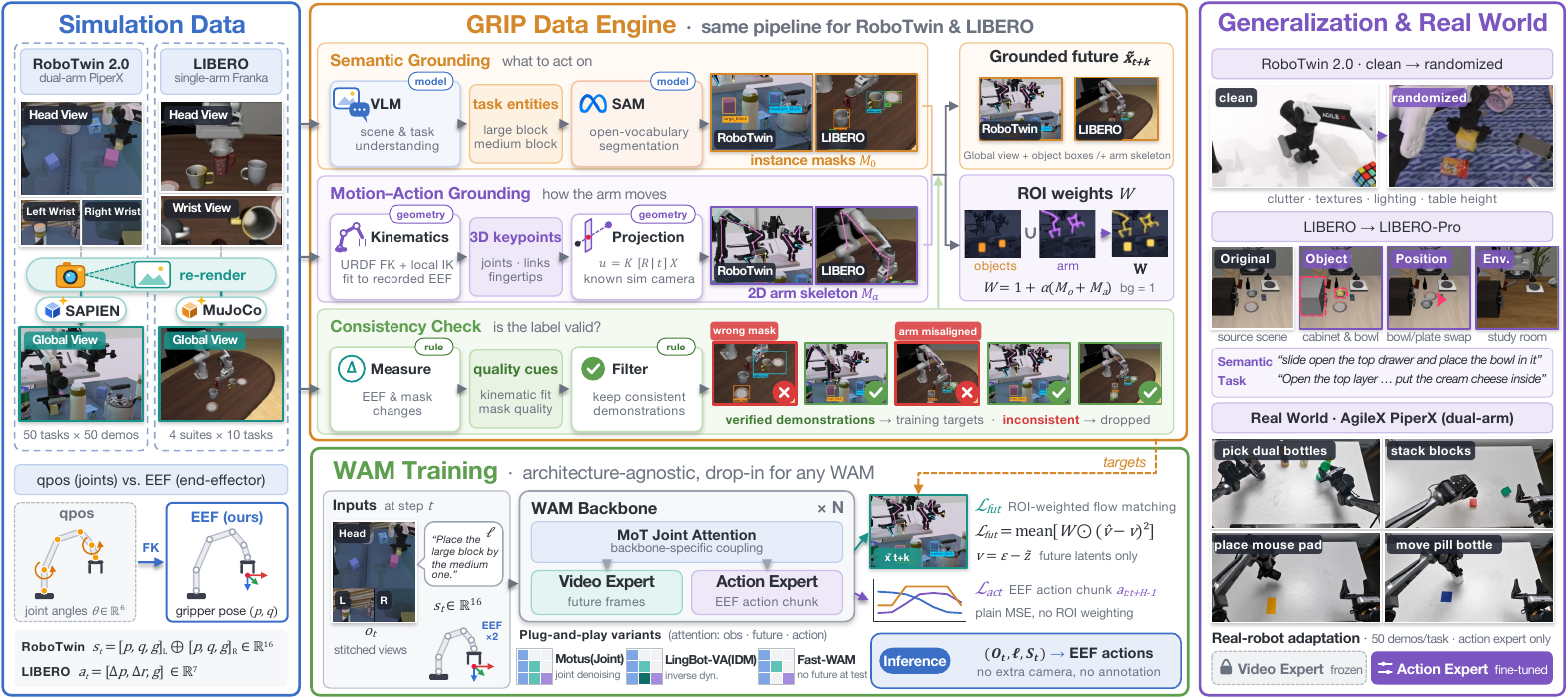}
    \caption{\textbf{Overview of GRIP.}
    \textbf{Simulation Data:} For RoboTwin~2.0 and LIBERO, we render a synchronized global view alongside the onboard views and represent states and actions in EEF space.
    \textbf{GRIP Data Engine:} \emph{Semantic grounding} (VLM and SAM~3.1) segments task-relevant objects, \emph{motion-action grounding} projects URDF-based whole-arm keypoints onto the global view, and a \emph{consistency check} removes inconsistent windows, yielding grounded future targets $\tilde{x}$ and ROI weights $W$.
    \textbf{WAM Training:} From the unchanged inputs $(o_t,\ell,s_t)$, the WAM predicts grounded future latents under an ROI-weighted loss $\mathcal{L}_{\text{fut}}$ and EEF actions under $\mathcal{L}_{\text{act}}$; this applies to joint, IDM, and Fast-WAM variants and requires no global view or annotation at inference.
    \textbf{Evaluation and Real-World Transfer:} We evaluate on RoboTwin~2.0 and LIBERO-PRO, and transfer to a dual-arm AgileX PiperX robot by fine-tuning only the action expert.}
%   \caption{\textbf{Overview of GRIP.}
% \textbf{Simulation Data:} for dual-arm RoboTwin~2.0 (three onboard views) and single-arm Franka LIBERO (two onboard views) trajectories, we re-render a
% synchronized global view alongside the onboard views, and unify robot states and actions in end-effector (EEF) space.
% \textbf{GRIP Data Engine:} \emph{semantic grounding} segments task-relevant objects with
% a VLM and SAM~3.1; \emph{motion-action grounding} fits URDF kinematics to the recorded
% EEF poses and projects the resulting arm keypoints onto the global camera; a
% \emph{consistency check} discards windows with inconsistent masks or kinematics. The
% outputs are grounded future targets $\tilde{x}$ and ROI weights $W$ over object and arm regions.
% \textbf{WAM Training:} conditioned on the unchanged onboard views $o_t$, instruction
% $\ell$, and EEF state $s_t$, the WAM predicts the grounded global-view future latents
% under an ROI-weighted flow-matching loss $\mathcal{L}_{\text{fut}}$ (applied to future latents only) and EEF actions under $\mathcal{L}_{\text{act}}$.
% The supervision is architecture-agnostic and applies to joint, IDM, and Fast-WAM
% variants; inference uses onboard views only, with no global camera or annotation.
% \textbf{Generalization \& Real World:} we evaluate under RoboTwin clean-to-randomized
% shifts and LIBERO-Pro perturbations, and adapt to a dual-arm AgileX PiperX robot from a
% few demonstrations by freezing the video expert and fine-tuning only the action expert.}
  \label{fig:method}
\end{figure*}

Building on these observations, we propose GRIP (\cref{fig:method}), an architecture-agnostic framework that turns visual \emph{foresight} into physical \emph{insight} by grounding future prediction in the physical dynamics of robotic manipulation.
GRIP revisits both \emph{what} future prediction targets and \emph{where} it is emphasized.
Rather than predicting what the onboard cameras will see, a GRIP-trained policy learns to predict futures that make global scene context, motion-action coordination, and task-relevant spatial relationships explicit (\cref{sec:grip_engine}).
Both designs act on training supervision alone, so the policy still acts from onboard views at test time and transfers to real robots with minimal adaptation (\cref{sec:inference}).

\subsection{Physically Grounded Future Targets} \label{sec:grip_engine}
GRIP keeps the onboard views as the input $o_t$ but replaces the prediction target with a \emph{grounded global-view future} $\tilde x_{t+1:t+K}$.
The Data engine (\cref{fig:method}) automatically constructs these targets offline from simulated demonstrations, exploiting their additional viewpoints and exact kinematics.

% GRIP retains the onboard views as the conditioning input $o_t$ and changes the prediction target to a \emph{grounded global-view future} $\tilde x_{t+1:t+K}$ that captures the full robot, task-relevant objects, and arm motion.
% Using simulated demonstrations, where extra cameras and exact robot kinematics are available, we use the GRIP Data Engine (\cref{fig:method}) to construct these targets offline in four steps, without changing model inputs or real-robot data collection (\cref{sec:inference}).

\noindent\textbf{Global-view rendering.}
To expose global scene context, we replay each demonstration in its simulator, namely SAPIEN~\citep{xiang2020sapien} for RoboTwin~2.0~\citep{chen2025robotwin} and MuJoCo~\citep{todorov2012mujoco} for LIBERO~\citep{liu2023libero}, and render a time-synchronized third-person view of the full robot and workspace.
% To provide global scene context, we replay each trajectory in its simulator, \ie, SAPIEN~\citep{xiang2020sapien} for RoboTwin~2.0~\citep{chen2025robotwin} and MuJoCo~\citep{todorov2012mujoco} for LIBERO~\citep{liu2023libero}.
% We then render a time-synchronized third-person \emph{global view} covering the full robot (both arms on RoboTwin~2.0 and the single Franka arm on LIBERO) and the workspace.
% The known camera intrinsics and extrinsics enable the 3D-to-2D projection in motion--action grounding.

\noindent\textbf{Semantic grounding.}
To highlight task-relevant spatial relationships, Qwen3.8-27B~\citep{qwen2026qwen38} identifies the relevant entities (\eg, the manipulated object and the placement target) from the instruction and key frames, and SAM~3.1~\citep{meta2026sam31}, prompted with their names, segments them in the global view to produce object masks $M_o$.
% We use the vision-language model Qwen3.8-27B~\citep{qwen2026qwen38} to identify task-relevant entities (\eg, the manipulated object and placement target) from the instruction and key frames.
% We then use these entity names as prompts for SAM~3.1~\citep{carion2025sam3} to perform open-vocabulary instance segmentation in the global view, yielding per-frame object masks $M_o$.
% We overlay labeled bounding boxes derived from these masks onto the global-view frames.

\noindent\textbf{Motion--action grounding.}
To connect actions with what is predicted, we render each EEF action visible as the whole-arm motion that realizes it. Specifically, we recover joint configurations matching the recorded EEF poses from the robot's URDF, using forward kinematics for initialization and local inverse kinematics for refinement, and project the joint, link, and fingertip keypoints into the global view via $u = K[R\,|\,t]\,X$. The resulting 2D skeleton also encodes the gripper state via fingertip separation and defines an arm mask $M_a$ weighting joints and fingertips above links.

% To specify \emph{how} each EEF action is realized by whole-arm motion, we use the robot's URDF to recover joint configurations whose forward kinematics match the recorded EEF poses, and refine these configurations with local inverse kinematics.
% We then project the resulting 3D keypoints of joints, link segments, and fingertips into the global view via $u = K[R\,|\,t]\,X$, using the known camera intrinsics $K$ and extrinsics $[R\,|\,t]$.
% The projected 2D arm skeleton also encodes the gripper state through the separation between its fingertip keypoints.
% We use this skeleton to define an arm mask $M_a$ that assigns higher weights to joints and fingertips than to links.

\noindent\textbf{Verification and target composition.}
After discarding the few demonstrations with inconsistent kinematic fits or unstable object masks (0.25\% on RoboTwin and 0.53\% on LIBERO), we overlay the labeled object boxes and arm skeleton onto the global view to obtain the target $\tilde x_{t+1:t+K}$, while $(M_o, M_a)$ define the ROI weights in \cref{sec:training_deploy}.
\subsection{Physically Focused Future Supervision} \label{sec:training_deploy}

% While \cref{sec:grip_engine} specifies \emph{what} the model predicts, we next describe \emph{where} future-prediction supervision is emphasized and how it applies across WAM paradigms.
Having defined \emph{what} the model predicts in \cref{sec:grip_engine}, we now specify \emph{where} future supervision is emphasized and how it integrates with different WAM coupling schemes.

\noindent\textbf{ROI weights.}
Using the object masks $M_o$ and arm mask $M_a$ obtained in \cref{sec:grip_engine}, we construct a spatial weight map
\begin{equation}
    W = 1 + \alpha\,(M_o + M_a),
    \label{eq:roi}
\end{equation}
where the background keeps unit weight and $\alpha\ge 0$ controls the emphasis on task-relevant objects and the robot arms. 
We downsample $W$ to the spatial and temporal resolution of the VAE latents by averaging, and normalize it to unit mean per sample.
The resulting $\bar W$ redistributes supervision toward the foreground without changing the overall loss scale, and reduces to uniform weighting when $\alpha=0$.
% We use the object and arm masks $M_o$ and $M_a$ from \cref{sec:grip_engine} to construct a spatial weight map that assigns greater weight to robot arms and task-relevant objects:
% \begin{equation}
%   W = 1 + \alpha\,(M_o + M_a),
%   \label{eq:roi}
% \end{equation}
% where $\alpha\ge 0$ controls the foreground emphasis and the background retains unit weight.
% A single coefficient $\alpha$ suffices since $M_a$ already assigns higher weights to joints and fingertips than to links.
% We area-pool $W$ to the latent resolution, average it temporally per latent frame, and normalize it to unit mean per sample, yielding $\bar W$ that preserves the overall loss scale relative to $\mathcal{L}_{\text{act}}$.

\noindent\textbf{Training objective.}
Conditioned on the unchanged onboard context $c_t=(o_t,\ell,s_t)$, the video expert performs cross-view prediction of the grounded global-view future latents $\tilde z_{t+1:t+K}=\mathcal{E}(\tilde x_{t+1:t+K})$, with velocity target $v=\epsilon-\tilde z_{t+1:t+K}$.
We use the normalized weights $\bar W$ to compute the ROI-weighted flow-matching loss:
\begin{equation}
  \mathcal{L}_{\text{fut}} = \mathbb{E}\Big[\operatorname{mean}\big(\bar W \odot (\hat v-v)^2\big)\Big],
  \label{eq:roi_loss}
\end{equation}
where $\odot$ denotes element-wise multiplication, and the squared error is averaged over latent channels before applying $\bar W$.
The loss is applied only to future latents $\tilde z_{t+1:t+K}$.
The action expert is trained with the unweighted loss $\mathcal{L}_{\text{act}}$ in \cref{eq:fm}, and the two losses are combined using \cref{eq:wam}.

\noindent\textbf{Compatibility across WAM paradigms.}
As a supervision-level design, GRIP applies to WAMs regardless of how prediction and action are coupled: the grounded future is denoised jointly with actions in Motus~\citep{bi2025motus}, generated before actions in the autoregressive inverse-dynamics model LingBot-VA~\citep{li2026lingbotva}, and used only as a training signal in Fast-WAM~\citep{yuan2026fastwam}.
In each case, grounded future supervision shapes the representations that action generation draws on, without requiring architecture-specific designs.
To obtain an action interface independent of arm kinematics, we adapt the state and action heads of Motus and Fast-WAM, which originally operate in joint space, to the EEF space natively used by LingBot-VA via forward and inverse kinematics.

\subsection{Inference and Real-Robot Transfer} \label{sec:inference}

\noindent\textbf{Inference.}
At test time, the policy acts from the onboard context $c_t=(o_t,\ell,s_t)$ alone, requiring neither a global camera nor VLM or SAM annotations. Motus and LingBot-VA still generate grounded global-view futures as part of their native inference procedures, whereas Fast-WAM generates actions without predicting the future.

% At test time, the policy takes only onboard views, the language instruction, and the current EEF state $c_t=(o_t,\ell,s_t)$ as input, without requiring an external global camera or VLM/SAM annotations.
% Motus and LingBot-VA both generate the grounded global-view future during inference, but follow different schedules.
% Motus denoises future videos jointly with actions, whereas LingBot-VA generates future frames before inferring actions.
% In contrast, Fast-WAM skips future generation at inference.

\noindent\textbf{Real-robot transfer.}
Real-robot transfer requires no grounded targets, which would otherwise call for calibrated global cameras and per-frame annotations.
We freeze the video expert and fine-tune only the action expert with $\mathcal{L}_{\text{act}}$ on a few onboard-view real demonstrations (\cref{sec:exp_setup}), retaining the predictive representation learned with GRIP while adapting action generation to the real-world domain.

\raggedbottom
\setlength{\textfloatsep}{10pt plus 2pt minus 2pt}
\setlength{\floatsep}{8pt plus 2pt minus 2pt}
\setlength{\dblfloatsep}{8pt plus 2pt minus 2pt}
\setlength{\intextsep}{8pt plus 2pt minus 2pt}
\begin{table*}[t]
  \centering
  \caption{\textbf{Simulation results.} Success rates (\%) on RoboTwin~2.0 and LIBERO-PRO. GRIP is applied to three WAMs with different coupling schemes, and $\Delta$ denotes the change over the corresponding backbone. The best result in each column is in \textbf{bold}.}
  \label{tab:sim}
  \small
\setlength{\tabcolsep}{5.5pt}
\renewcommand{\arraystretch}{1.0}
\vspace{-2pt}
{%
  \begin{tabular}{l cc >{\columncolor{tableblue}}c cccc >{\columncolor{tableblue}}c}
    \toprule
    \multirow{2}{*}{\textbf{Method}} & \multicolumn{3}{c}{\textbf{RoboTwin~2.0}} & \multicolumn{5}{c}{\textbf{LIBERO-PRO}} \\
    \cmidrule(lr){2-4} \cmidrule(lr){5-9}
    & \textbf{clean2clean} & \textbf{clean2random} & \textbf{Avg.} & \textbf{Position} & \textbf{Semantic} & \textbf{Environment} & \textbf{Object} & \textbf{Avg.} \\
    \midrule
    \multicolumn{9}{c}{\textit{Vision-Language-Action Models}} \\
    \midrule
    $\pi_0$~\citep{black2024pi0}                     & 46.42 & 16.34 & 31.38 & 0.00  & 89.75 & 38.75 & 80.50 & 52.25 \\
    $\pi_{0.5}$~\citep{physicalintelligence2025pi05} & 70.70 & 46.00 & 58.35 & 20.75 & 95.75 & 52.75 & 86.00 & 63.81 \\
    \midrule
    \rowcolor{tablegray}
    \multicolumn{9}{c}{\textbf{World Action Models (+ GRIP)}} \\
    \midrule
    Motus~\citep{bi2025motus}            & 78.20 & 45.90 & 62.05 & 16.25 & 95.50 & 46.75 & 86.75 & 61.31 \\
    \quad + GRIP                         & 79.65 & \textbf{56.85} & \textbf{68.25} & \textbf{24.75} & 95.25 & \textbf{55.00} & 88.50 & \textbf{65.88} \\
    \quad $\Delta$                       & \up{1.45} & \up{10.95} & \up{6.20} & \up{8.50} & \dn{0.25} & \up{8.25} & \up{1.75} & \up{4.56} \\
    \midrule
    LingBot-VA~\citep{li2026lingbotva}   & 79.65 & 37.75 & 58.70 & 6.00 & \textbf{98.00} & 45.50 & 84.25 & 58.44 \\
    \quad + GRIP                         & \textbf{80.20} & 42.75 & 61.48 & 20.50 & 97.25 & 50.00 & \textbf{88.75} & 64.13 \\
    \quad $\Delta$                       & \up{0.55} & \up{5.00} & \up{2.78} & \up{14.50} & \dn{0.75} & \up{4.50} & \up{4.50} & \up{5.69} \\
    \midrule
    Fast-WAM~\citep{yuan2026fastwam}     & 71.95 & 1.50 & 36.73 & 0.50 & 82.25 & 31.75 & 73.00 & 46.88 \\
    \quad + GRIP                         & 74.55 & 12.75 & 43.65 & 2.25 & 82.75 & 40.00 & 80.25 & 51.31 \\
    \quad $\Delta$                       & \up{2.60} & \up{11.25} & \up{6.93} & \up{1.75} & \up{0.50} & \up{8.25} & \up{7.25} & \up{4.44} \\
    \bottomrule
  \end{tabular}
  }
\end{table*}

\begin{figure*}[ht]
\centering\setlength{\abovecaptionskip}{8pt}\includegraphics[width=\textwidth]{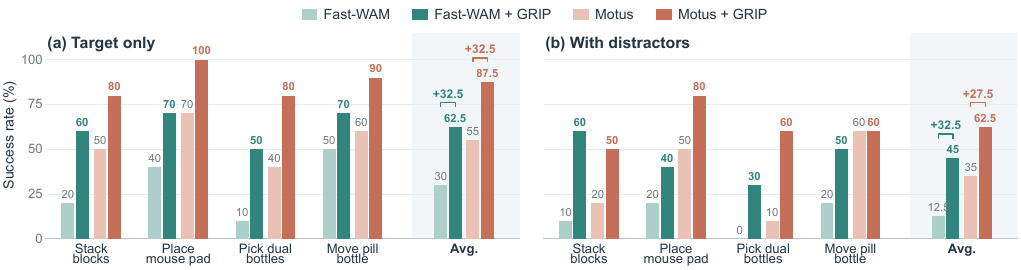}
\caption{\textbf{Real-world results on the dual-arm AgileX PiperX robot.} Success rates (\%) over $10$ paired trials per task and setting. Shaded groups show four-task averages, and brackets indicate GRIP gains (percentage points). Exact success counts and task setups are in tab.~\ref{tab:real}.}
% \caption{\textbf{Real-world results on the dual-arm AgileX PiperX robot.}
% Success rates (\%) over $10$ paired trials per task and setting.
% Shaded groups show four-task averages. Brackets indicate GRIP gains (percentage points).
% See \cref{fig:real_scene} for task setups (supplementary material).}
% \caption{\textbf{Real-world results on the dual-arm AgileX PiperX robot.} Success rates (\%) over $10$ paired trials per task and setting. Shaded groups show the four-task averages; brackets indicate GRIP gains in percentage points. Task setups are shown in \cref{fig:real_scene} in the supplementary material.}
\label{fig:real}
\end{figure*}

\begin{figure*}[t]
\centering\setlength{\abovecaptionskip}{8pt}\includegraphics[width=\textwidth]{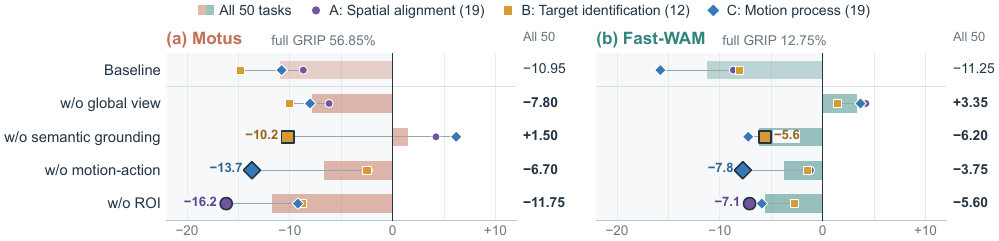}
% \caption{\textbf{Component ablations on RoboTwin~2.0 (\emph{clean2random}).} 
% Changes in success relative to full GRIP (points): bars average all $50$ tasks, and markers average three task types, namely spatial alignment (A, $19$), target identification (B, $12$), and motion process (C, $19$). \emph{Baseline} removes all components; outlined markers mark each component's matched type. Task assignments and per-task results are in Suppl.~\ref{sec:suppl_ablation}.}
  \caption{\textbf{Component ablations on RoboTwin~2.0
  (\emph{clean2random}).}
  Changes in success relative to full GRIP (points):
  bars average all $50$ tasks, and markers average three
  task types: spatial alignment (A, $19$), target
  identification (B, $12$), and motion process (C,
  $19$).
  \emph{Baseline} removes all components; outlined
  markers mark each component's matched type.
  Task assignments and per-task results are in
  Suppl.~\ref{sec:suppl_ablation}.}
% Bars show the change in mean success over all $50$ tasks relative to full GRIP (percentage points), and markers show the change within three task types: spatial alignment (A, $19$ tasks), target identification (B, $12$), and motion process (C, $19$). \emph{Baseline} removes all GRIP components. Grey segments span the task-type range, and outlined markers highlight each component's matched task type. 
% Task assignments and per-task results are in Suppl.~\ref{sec:task_types} and \ref{sec:suppl_ablation}.}
% \caption{\textbf{Component ablations on RoboTwin~2.0 (clean2random).}
% Bars show changes in mean success over all $50$ tasks, while markers show changes within three task types: spatial alignment (A, $19$ tasks), target identification (B, $12$), and motion process (C, $19$).
% Changes are relative to full GRIP (percentage points).
% Grey segments span the task-type range, and outlined markers highlight A under ROI removal, B under semantic-grounding removal, and C under motion--action removal.
% Task assignments and scene examples appear in \cref{sec:task_types}.}
\label{fig:ablation}
\end{figure*}

\setlength{\dbltextfloatsep}{8pt plus 2pt minus 2pt}

\begin{figure*}[!t]
\centering\setlength{\abovecaptionskip}{8pt}\includegraphics[width=\textwidth]{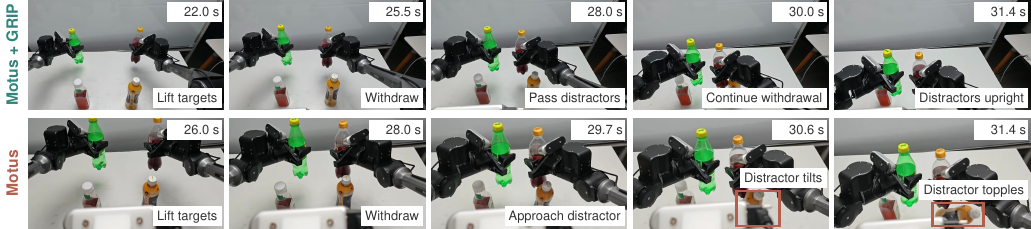}
% \caption{\textbf{Real-world execution on \texttt{pick\_dual\_bottles} with distractors.} Both policies lift the two target bottles, but Motus collides with and topples the orange distractor bottle during withdrawal (red boxes), whereas Motus~+~GRIP clears both distractors and keeps them upright. Additional real-world comparisons are in \cref{sec:suppl_real_cases}.}
 \caption{\textbf{Real-world execution on \texttt{pick\_dual\_bottles} with distractors.}
Both policies lift the target bottles, but Motus topples the orange distractor during withdrawal, whereas Motus~+~GRIP keeps both distractors upright.
More cases are in Suppl.~\ref{sec:suppl_real_cases}.}
\label{fig:real_cases}
\end{figure*}
\section{Experiments} \label{sec:exp}

We evaluate GRIP in simulation and the real world to answer three questions:
(1)~Does turning visual foresight into physical insight improve generalization across WAMs with different coupling schemes (\cref{sec:main_results})?
(2)~Do the gains from simulated grounded supervision transfer to real robots with only onboard views (\cref{sec:exp_real})?
(3)~Where do the gains come from, and how do they manifest in the policy's predictions and behavior (\cref{sec:ablation,sec:analysis})?

% (2)~Do representations learned from simulated grounded targets transfer to a real robot using only onboard views?
% (3)~How do the individual grounding cues and region weights contribute across manipulation demands and shape the model's predictions and execution?

% ---------------------------------------------------------------------------------------------

\subsection{Experimental Setup} \label{sec:exp_setup}

\noindent\textbf{Simulation Benchmarks.}
We evaluate generalization on two complementary benchmarks. RoboTwin~2.0~\citep{chen2025robotwin} tests bimanual manipulation: models are trained on $200$ clean demonstrations per task across $50$ tasks and evaluated in clean (\emph{clean2clean}) and randomized (\emph{clean2random}) scenes.
LIBERO-PRO~\citep{zhou2025liberopro} tests single-arm manipulation under four perturbation types, separating scene shifts (\emph{Position}, \emph{Object}, and \emph{Environment}) from instruction shifts (\emph{Semantic}). Models are trained on 1,693 LIBERO demonstrations.
We report success rates (\%) and gains in points.

\noindent\textbf{Real-world.}
We deploy policies on a dual-arm AgileX PiperX robot with one overhead and two wrist cameras, covering two single-arm tasks (\texttt{place\_mouse\_pad}, \texttt{move\_pillbottle\_pad}) and two bimanual tasks (\texttt{stack\_blocks\_two}, \texttt{pick\_dual\_bottles}).
Each policy is fine-tuned on $50$ demonstrations per task and evaluated over $10$ trials, with and without task-irrelevant distractors, from matched initial object poses.
During execution, consecutive action chunks are blended with real-time chunking~\citep{black2025rtc} and EEFs are interpolated to $30$\,Hz.

% We deploy policies on a dual-arm AgileX PiperX robot equipped with one overhead camera and two wrist cameras. The evaluation covers two single-arm tasks (\texttt{place\_mouse\_pad}, \texttt{move\_pillbottle\_pad}) and two bimanual tasks (\texttt{stack\_blocks\_two}, \texttt{pick\_dual\_bottles}).
% Each policy is fine-tuned on $50$ demonstrations per task and evaluated over $10$ trials, with and without task-irrelevant distractors, from matched initial object poses.
% During execution, action chunks are blended via real-time chunking~\citep{black2025rtc}.

\noindent\textbf{Baselines and adaptation.}
We compare with the VLA models $\pi_0$~\citep{black2024pi0} and $\pi_{0.5}$~\citep{physicalintelligence2025pi05}, and three WAMs with different couplings: Motus~\citep{bi2025motus} (joint denoising), LingBot-VA~\citep{li2026lingbotva} (autoregressive inverse dynamics), and Fast-WAM~\citep{yuan2026fastwam} (training-only video prediction).
To ensure a controlled comparison, we apply GRIP to each WAM while keeping the backbone, training data, and training schedule identical to those of its corresponding baseline.
The same protocol holds on real robots, where both GRIP and the baselines freeze the video expert and fine-tune only the action expert.
All implementation and evaluation details are in Suppl.~\ref{sec:exp_details}.
% We compare with the VLA models $\pi_0$~\citep{black2024pi0} and $\pi_{0.5}$~\citep{physicalintelligence2025pi05}, and three WAMs spanning distinct video--action coupling schemes: Motus~\citep{bi2025motus} (joint denoising), LingBot-VA~\citep{li2026lingbotva} (autoregressive inverse dynamics), and Fast-WAM~\citep{yuan2026fastwam} (predictive co-training without test-time video generation).
% For each WAM backbone, GRIP changes only the future-prediction targets and spatial loss weighting, with all other settings matched.
% For real-robot adaptation, both GRIP and the corresponding baselines freeze the video expert and fine-tune only the action expert on real-world demonstrations.

% Full training and adaptation hyperparameters are listed in \cref{sec:exp_details}.

% ---------------------------------------------------------------------------------------------

\subsection{Main Results} \label{sec:main_results}

\subsubsection{Simulation Results}
\Cref{tab:sim} summarizes the results on both benchmarks, with per-task results in Suppl. Tab.~\ref{tab:suppl_main}. GRIP improves the average success of all three WAMs, by $6.20$, $2.78$, and $6.93$ points on RoboTwin~2.0 and by $4.56$, $5.69$, and $4.44$ points on LIBERO-PRO for Motus, LingBot-VA, and Fast-WAM, respectively. Motus~+~GRIP achieves the best average on both benchmarks ($68.25\%$ and $65.88\%$), surpassing the representative VLA baseline, $\pi_{0.5}$, by $9.90$ and $2.07$ points.

\noindent\textbf{Gains concentrate under scene shift.}
On RoboTwin~2.0, GRIP leaves in-domain performance largely intact but substantially improves robustness to randomized scenes: the \emph{clean2random} gains ($5.00$ to $11.25$ points) are four to nine times the \emph{clean2clean} changes ($0.55$ to $2.60$ points).
The clean-to-randomized gap thus shrinks for every backbone, by $9.50$, $4.45$, and $8.65$ points for Motus, LingBot-VA, and Fast-WAM, and GRIP improves Motus on $34$ of $50$ tasks under \emph{clean2random}.   
LIBERO-PRO, which evaluates different perturbation types separately, further supports this finding: GRIP improves performance across perturbation settings, with the largest gains under object-position changes (up to $+14.50$ points).
These results mirror the diagnosis in \cref{sec:observations} that future modeling matters mainly out of domain.

\noindent\textbf{Gains persist even without test-time future prediction.}
Fast-WAM does not generate futures at inference, so the grounded targets affect it only through training.
GRIP still raises its \emph{clean2random} success by $11.25$ points and its LIBERO-PRO average by $4.44$ points, and $33$ of its $46$ zero-success \emph{clean2random} tasks achieve nonzero success.

\subsubsection{Real-World Results} \label{sec:exp_real}
\begin{wraptable}{r}{0.5\textwidth}
\vspace{-12pt}
\centering
\caption{\textbf{Real-robot inference cost} on an RTX 4090 (24\,GB).}
\label{tab:efficiency}
\small
\setlength{\tabcolsep}{3pt}
\renewcommand{\arraystretch}{0.95}
\setlength{\aboverulesep}{1.5pt}
\setlength{\belowrulesep}{2pt}
\vspace{-2pt}
\begin{tabular*}{0.46\textwidth}{@{}l@{\extracolsep{\fill}}cccc@{}}  
\toprule  
\textbf{Method} & \textbf{Future} & \textbf{Latency} & \textbf{Memory} & \textbf{Success} \\[-1pt]
 & \textbf{gen.} & \textbf{(ms)} & \textbf{(GB)} & \textbf{(\%)} \\
\midrule  
Fast-WAM~\citep{yuan2026fastwam} & \xmark & $322$ & $15.70$ & $21.25$ \\  
\quad + GRIP                      & \xmark & $331$ & $15.70$ & $53.75$ \\  
\midrule  
Motus~\citep{bi2025motus}         & \cmark & $595$ & $21.94$ & $45.00$ \\  
\quad + GRIP                      & \cmark & $598$ & $22.33$ & $\mathbf{75.00}$ \\  
\bottomrule
\end{tabular*}
\vspace{-6pt}
\end{wraptable}
\Cref{fig:real} reports the real-world results, with exact success counts in Suppl. Tab.~\ref{tab:real}.
Although deployment uses neither a global camera nor grounding annotations, GRIP improves on the baseline in $15$ of the $16$ task--setting--backbone combinations and matches it in the other, a mean gain of $31.25$ points.
With target objects only, GRIP raises average success from $30.0\%$ to $62.5\%$ for Fast-WAM and from $55.0\%$ to $87.5\%$ for Motus.
Distractors lower the success of every policy, yet GRIP retains its advantage ($12.5\%\rightarrow45.0\%$ for Fast-WAM and $35.0\%\rightarrow62.5\%$ for Motus), and with distractors present both GRIP variants even exceed their baselines evaluated without distractors.
The gains are largest on the bimanual tasks, averaging $38.75$ points compared with $23.75$ points on the single-arm tasks.
Since GRIP and the baselines share the same real-world fine-tuning protocol with a frozen video expert, these improvements suggest that the predictive representation learned with GRIP in simulation transfers to real hardware. GRIP adds negligible inference overhead on a single RTX 4090 (Tab.~\ref{tab:efficiency}).

% \Cref{fig:real} reports the real-robot evaluation (exact counts in \cref{tab:real}).
% Although neither a global camera nor grounding annotations are used at deployment, GRIP improves performance in $15$ of the $16$ task--setting--backbone combinations and matches the baseline in the remaining one, yielding a mean gain of $31.25$ points across the four backbone--setting averages.
% In the \emph{target-only} setting, GRIP raises four-task average success from $30.0\%$ to $62.5\%$ for Fast-WAM and from $55.0\%$ to $87.5\%$ for Motus (reaching $10/10$ on \texttt{place\_mouse\_pad}).
% Adding distractors degrades every policy, yet GRIP maintains gains of $+32.5$ points on Fast-WAM ($12.5\% \to 45.0\%$) and $+27.5$ points on Motus ($35.0\% \to 62.5\%$).
% Remarkably, with distractors present, both Motus~+~GRIP ($62.5\%$) and Fast-WAM~+~GRIP ($45.0\%$) outperform their respective unperturbed \emph{target-only} baselines ($55.0\%$ and $30.0\%$).
% Because the video expert remains frozen during real-world fine-tuning, these improvements show that the grounded predictive representation learned in simulation transfers effectively to real hardware.

% ---------------------------------------------------------------------------------------------
\subsection{Ablation Study} \label{sec:ablation}

We ablate each of GRIP's four components on Motus and Fast-WAM under RoboTwin~2.0 \emph{clean2random} (\cref{fig:ablation}; per-task results in Suppl.~Tabs.~\ref{tab:ablation_motus} and~\ref{tab:ablation_fastwam}). 
Beyond the $50$-task mean, we group tasks by their primary demand into \emph{spatial alignment} (A, $19$ tasks), \emph{target identification} (B, $12$), and \emph{motion process} (C, $19$), as detailed in Suppl.~\ref{sec:task_types}.

% \noindent\textbf{GRIP's components play complementary roles.}
\noindent\textbf{Components contribute differently across backbones.}
Removing ROI weighting causes the largest drop on Motus ($-11.75$ points), bringing it slightly below the baseline, and lowers Fast-WAM by $5.60$ points.
Removing motion--action grounding degrades both backbones ($-6.70$ and $-3.75$), whereas removing semantic grounding lowers Fast-WAM by $6.20$ points but leaves Motus nearly unchanged ($+1.50$).
The global view shows the strongest dependence on the backbone: it is important for Motus, which generates futures jointly with actions ($-7.80$ without it), but not for Fast-WAM, which uses future prediction only during training ($+3.35$ without it).
Overall, no single component accounts for GRIP's gains, and their contributions vary with how each backbone couples prediction and action.
% Since the 50-task mean aggregates these effects, we next examine them by task type.

\noindent\textbf{Components address distinct manipulation demands.}
Since the 50-task mean aggregates these effects, we compare component removals within each task type. Spatial-alignment tasks suffer most without ROI weighting ($-16.2$ on Motus and $-7.1$ on Fast-WAM), target-identification tasks without semantic grounding ($-10.2$ and $-5.6$), and motion-process tasks without motion--action grounding ($-13.7$ and $-7.8$).
Each task type thus relies most on the component that makes its primary demand explicit in the predicted future.
This correspondence also explains the flat Motus average without semantic grounding, as its target-identification losses, \eg, \texttt{blocks\_ranking\_rgb} dropping from $60.0\%$ to $15.0\%$, are offset by changes on the other two types.
The pattern is largely insensitive to ambiguous task assignments: across all $511$ reassignments of the $9$ ambiguous tasks, four of the six pairings hold in every case, and the other two hold in $77\%$ and $50\%$ of cases.

\subsection{Analysis} \label{sec:analysis}
% \subsection{Analysis: Grounded Predictions and Execution Behavior} \label{sec:analysis}

% To understand how grounded supervision translates into improved control, we examine both the video expert's internal predictions in simulation and the policy's physical rollouts on the real robot.
To understand how grounded supervision translates into improved control, we examine the video expert's predictions in simulation and the policy's rollouts on the real robot.

\begin{wrapfigure}{r}{0.53\textwidth}
\vspace{-10pt}
\centering\setlength{\abovecaptionskip}{8pt}\includegraphics[width=0.5\textwidth]{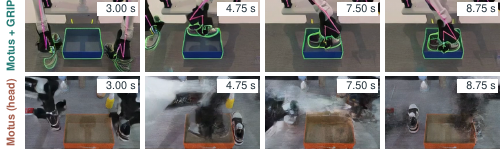}
\caption{\textbf{Predicted futures for shoe placement on RoboTwin~2.0.} 
GRIP global-view crop (top) and Motus head view (bottom).
% Action-aligned key frames from paired rollouts: GRIP global-view crop (top) and Motus head view (bottom).  
Full views and more cases are Fig.~\ref{fig:suppl_pred_shoes} in Suppl.~\ref{sec:suppl_pred_cases}.}

% \caption{\textbf{Predicted shoe transport on RoboTwin~2.0.}
% Action-aligned key frames from paired rollouts with matched initial poses: Motus~+~GRIP (global-view crop) and Motus (head-view crop).
% GRIP predicts the arm skeleton and shoe moving into the box, whereas Motus shows gripper motion while a shoe remains beside the box.
% See \cref{sec:suppl_pred_cases} for full onboard views and additional tasks.}
% \caption{\textbf{Predicted shoe transport on RoboTwin~2.0.} Action-aligned key frames from paired rollouts with matched initial poses, comparing Motus~+~GRIP (global-view crop) against Motus (head-view crop). GRIP predicts the arm skeleton and shoe moving into the box, whereas Motus shows gripper motion while a shoe remains beside the box. Full onboard views and additional tasks are provided in \cref{sec:suppl_pred_cases}.}
\label{fig:pred_video}
\vspace{-8pt}
\end{wrapfigure}
\noindent\textbf{Grounded predictions depict how interactions unfold.}
\Cref{fig:pred_video} compares video-expert outputs from paired RoboTwin~2.0 rollouts with matched initial poses. In the Motus head-view prediction, the grippers move toward the box while the shoe remains beside it. GRIP instead predicts a global view in which the arm carries the shoe into the box, so arm motion and object placement appear together. 
% The additional cases in Suppl.~\ref{sec:suppl_pred_cases}, covering food placement, object scanning, and microphone handover, show the same contrast. 
% Across these cases, GRIP's predictions keep the arms, the manipulated object, and its target in a common view as the interaction progresses, whereas the onboard predictions of Motus mainly reflect local appearance changes, from which task progress is harder to infer.
Food-placement, object-scanning, and microphone-handover cases (Suppl.~\ref{sec:suppl_pred_cases}) show the contrast: GRIP predictions keep the arms, manipulated object, and target in a common view, whereas Motus predictions mainly capture local appearance changes, making task progress less clear.

\noindent\textbf{GRIP improves physical interactions in real-world execution.}
\Cref{fig:real_cases} shows \texttt{pick\_dual\_bottles} with distractors.
Both policies grasp and lift the two target bottles, but during withdrawal the Motus baseline knocks over the orange distractor, whereas Motus~+~GRIP keeps clear of both distractors.
Additional examples in Suppl.~\ref{sec:suppl_real_cases} show related baseline failures, such as grasping a pill bottle off-center and withdrawing without the block, which GRIP completes.
These failures, namely collisions and imprecise contact, match the failure modes identified in \cref{sec:observations}, and their reduction is consistent with GRIP's real-world gains (\eg, $1/10\rightarrow6/10$ on this task with distractors).

% \Cref{fig:pred_video} inspects action-aligned video-expert outputs from paired RoboTwin~2.0 rollouts with matched initial object poses.
% Because Motus predicts fragmented onboard views (\cref{fig:suppl_pred_shoes}), its head-view prediction exhibits gripper motion while the shoe remains beside the box, leaving the object--target relation weakly coupled to arm movement.
% In contrast, GRIP places both arms and the workspace into a single global frame, explicitly depicting the projected arm skeleton guiding the shoe-shaped region over and into the box.

% Additional predicted rollouts on food placement, object scanning, and microphone handover show consistent alignment in \cref{sec:suppl_pred_cases}.

% \noindent\textbf{Global spatial awareness reduces clutter collisions on the real robot.}
% \Cref{fig:real_cases} illustrates how this physically grounded representation manifests during real-world \texttt{pick\_dual\_bottles} execution with distractors.
% Although both policies grasp and lift the two target bottles, the Motus baseline fails to account for nearby obstacles during arm withdrawal, knocking over the orange distractor bottle.
% By contrast, Motus~+~GRIP maintains clearance around surrounding objects throughout the withdrawal trajectory and leaves both distractors upright.
% Together with the additional real-world examples in \cref{sec:suppl_real_cases} (showing off-center grasping and failed block lifting by the baseline), these behaviors explain GRIP's strong gains in cluttered real-world scenes.

\section{Conclusions, Limitations, and Future Work} 
% We investigated what future modeling contributes to WAMs and how to make it more useful for manipulation. Our diagnostic study shows that removing future modeling has little effect on in-domain performance but substantially weakens generalization under scene shifts. Motivated by this finding, GRIP combines grounded global-view targets with region-weighted supervision to emphasize whole-arm motion, task-relevant objects, and their spatial relations. Across WAM backbones, simulation and real-robot experiments show improved robustness without additional sensing or annotations at inference.
% \noindent\textbf{Conclusions.} 
We revisited what future prediction contributes to WAMs. Our diagnosis suggests that it acts largely as a training signal for generalization, freeing the prediction target from the policy's observations. GRIP grounds future prediction in the physical dynamics of manipulation, turning visual foresight into physical insight. Across WAMs with different paradigm, in simulation and on real robots, this yields more robust policies without extra sensing at deployment.
We hope this perspective encourages treating the prediction target as a design choice.

% \noindent\textbf{Limitations and future work.} GRIP remains constrained by the underlying WAMs: grounding the prediction target does not directly strengthen language understanding or task-level reasoning. Its limited changes under semantic perturbations provide no clear evidence of improved instruction understanding. When a policy misinterprets the target object or desired relation, more grounded predictions alone may not recover the intended behavior. Generated futures also retain geometric and motion inconsistencies, and generalization to compositional instructions and longer task sequences remains untested. Future work will combine GRIP with stronger multimodal backbones and more diverse instruction-conditioned robot data, and evaluate whether these improvements yield more reliable goal interpretation, multi-step execution, and failure recovery.
% \noindent\textbf{Limitations and future work.}
GRIP targets the physical side of manipulation and builds on pretrained WAMs, so language understanding and the fidelity of generated futures remain largely inherited from the backbone, consistent with the limited changes under semantic perturbations. Our evaluation also focuses on single tasks, leaving compositional instructions and longer task sequences for future study. Combining grounded supervision with stronger multimodal backbones and larger-scale, instruction-diverse robot data is a natural next step. 

\clearpage
% \section*{AI use statement}
% We used AI tools solely for proofreading and improving grammar, sentence structure, and readability. All research ideation, experimental design, implementation, experiments, analyses, and scientific conclusions were completed independently by the authors.
{\small
\bibliographystyle{ieeenat_fullname}
\bibliography{main}}
% Fit wide appendix tables to this layout without changing their contents.
\BeforeBeginEnvironment{tabular}{\adjustbox{max width=\linewidth}\bgroup}
\AfterEndEnvironment{tabular}{\egroup}
\clearpage
\appendix
\providecommand{\checkme}[1]{{\color{red}#1}} % red marks for items to fill in or verify; use {#1} before submission
\onecolumn
\setcounter{page}{1}
\raggedbottom
% non-floating figures/tables (placed where written) to keep the supplementary compact
\makeatletter
\newenvironment{suppfloat}[1]{\par\addvspace{8pt}\noindent\begin{minipage}{\linewidth}\centering\def\@captype{#1}}{\end{minipage}\par\addvspace{8pt}}
\makeatother
% denser float placement for the supplementary material
\renewcommand{\topfraction}{0.95}\renewcommand{\bottomfraction}{0.9}
\renewcommand{\textfraction}{0.05}\renewcommand{\floatpagefraction}{0.85}
\setcounter{topnumber}{3}\setcounter{bottomnumber}{2}\setcounter{totalnumber}{5}

\begin{center}
    {\Large\bfseries \thetitle\par}
    \vspace{0.5em}
    {\Large Supplementary Material\par}
\end{center}
\vspace{1em}

\startcontents[appendix]
\printcontents[appendix]{}{1}{}

\section{Per-Task Simulation Results} \label{sec:suppl_robotwin}

We report the complete per-task success rates (\%) across all $50$ tasks on RoboTwin~2.0~\citep{chen2025robotwin} for the diagnostic pre-study (\cref{tab:suppl_prestudy}) and the main simulation evaluation (\cref{tab:suppl_main}).
The two studies follow separate protocols, detailed in \cref{sec:exp_details}.

% ---------------------------------------------------------------------------------------------
\begin{table*}[!htbp]
  \centering
  \caption{\textbf{Per-task diagnostic pre-study results on RoboTwin~2.0.} Success rates (\%) across $50$ tasks comparing full WAMs and their \emph{action-only} variants in both in-domain (\textbf{ID}, trained on randomized scenes) and out-of-domain (\textbf{OOD}, trained on clean scenes) settings. ID corresponds to random2random and OOD to clean2random; models are trained on $500$ episodes per task and evaluated on the same $100$ held-out randomized episodes per task, aligned across models. Within each backbone and evaluation setting, the higher score is in \textbf{bold}.}
  \label{tab:suppl_prestudy}
  \scriptsize
  \setlength{\tabcolsep}{6.5pt}
  \renewcommand{\arraystretch}{1.04}
  \begin{tabular}{l cc cc cc cc}
    \toprule
    \multirow{3}{*}{\textbf{Task}} & \multicolumn{4}{c}{\textbf{Motus}} & \multicolumn{4}{c}{\textbf{LingBot-VA}} \\
    \cmidrule(lr){2-5} \cmidrule(lr){6-9}
    & \multicolumn{2}{c}{\textbf{WAM}} & \multicolumn{2}{c}{\textbf{Act-only}} & \multicolumn{2}{c}{\textbf{WAM}} & \multicolumn{2}{c}{\textbf{Act-only}} \\
    \cmidrule(lr){2-3} \cmidrule(lr){4-5} \cmidrule(lr){6-7} \cmidrule(lr){8-9}
    & \textbf{ID} & \textbf{OOD} & \textbf{ID} & \textbf{OOD} & \textbf{ID} & \textbf{OOD} & \textbf{ID} & \textbf{OOD} \\
    \midrule
    \texttt{adjust\_bottle} & \textbf{87} & \textbf{68} & 82 & 18 & \textbf{98} & \textbf{85} & 96 & 40 \\
    \rowcolor{tablegray}
    \texttt{beat\_block\_hammer} & \textbf{78} & \textbf{70} & 77 & 20 & \textbf{96} & \textbf{21} & 92 & 13 \\
    \texttt{blocks\_ranking\_rgb} & \textbf{95} & \textbf{56} & 92 & 3 & \textbf{95} & \textbf{11} & 93 & 0 \\
    \rowcolor{tablegray}
    \texttt{blocks\_ranking\_size} & 48 & \textbf{25} & \textbf{50} & 8 & \textbf{88} & \textbf{30} & 71 & 0 \\
    \texttt{click\_alarmclock} & 98 & \textbf{94} & 98 & 88 & 100 & 44 & 100 & \textbf{48} \\
    \rowcolor{tablegray}
    \texttt{click\_bell} & 100 & \textbf{94} & 100 & 93 & 100 & \textbf{91} & 100 & 44 \\
    \texttt{dump\_bin\_bigbin} & \textbf{84} & \textbf{81} & 69 & 10 & \textbf{98} & \textbf{35} & 94 & 11 \\
    \rowcolor{tablegray}
    \texttt{grab\_roller} & \textbf{100} & \textbf{89} & 99 & 23 & 100 & \textbf{77} & 100 & 42 \\
    \texttt{handover\_block} & 59 & \textbf{20} & \textbf{62} & 0 & 80 & 2 & \textbf{97} & \textbf{5} \\
    \rowcolor{tablegray}
    \texttt{handover\_mic} & \textbf{81} & \textbf{56} & 79 & 3 & 94 & \textbf{24} & \textbf{98} & 5 \\
    \texttt{hanging\_mug} & \textbf{34} & \textbf{7} & 31 & 0 & \textbf{41} & \textbf{1} & 39 & 0 \\
    \rowcolor{tablegray}
    \texttt{lift\_pot} & \textbf{96} & \textbf{27} & 94 & 0 & 99 & \textbf{15} & \textbf{100} & 0 \\
    \texttt{move\_can\_pot} & 55 & 0 & \textbf{60} & 0 & 86 & 2 & \textbf{88} & \textbf{4} \\
    \rowcolor{tablegray}
    \texttt{move\_pillbottle\_pad} & 86 & \textbf{44} & \textbf{92} & 5 & 96 & \textbf{5} & \textbf{98} & 0 \\
    \texttt{move\_playingcard\_away} & 98 & \textbf{58} & 98 & 13 & 100 & \textbf{45} & 100 & 4 \\
    \rowcolor{tablegray}
    \texttt{move\_stapler\_pad} & 76 & \textbf{10} & 76 & 0 & 71 & \textbf{1} & \textbf{82} & 0 \\
    \texttt{open\_laptop} & 75 & \textbf{53} & \textbf{78} & 13 & \textbf{96} & 52 & 86 & 52 \\
    \rowcolor{tablegray}
    \texttt{open\_microwave} & \textbf{80} & 2 & 79 & \textbf{9} & 60 & 28 & \textbf{96} & \textbf{38} \\
    \texttt{pick\_diverse\_bottles} & 84 & \textbf{63} & 84 & 18 & 83 & \textbf{13} & 83 & 5 \\
    \rowcolor{tablegray}
    \texttt{pick\_dual\_bottles} & \textbf{86} & \textbf{64} & 85 & 40 & \textbf{99} & \textbf{12} & 90 & 9 \\
    \texttt{place\_a2b\_left} & 66 & \textbf{19} & \textbf{77} & 3 & 88 & \textbf{36} & \textbf{93} & 0 \\
    \rowcolor{tablegray}
    \texttt{place\_a2b\_right} & \textbf{78} & \textbf{17} & 68 & 5 & 89 & \textbf{18} & \textbf{91} & 0 \\
    \texttt{place\_bread\_basket} & 95 & \textbf{65} & 95 & 45 & 92 & \textbf{28} & 92 & 8 \\
    \rowcolor{tablegray}
    \texttt{place\_bread\_skillet} & \textbf{80} & \textbf{59} & 70 & 35 & 87 & \textbf{18} & \textbf{93} & 0 \\
    \texttt{place\_burger\_fries} & 97 & \textbf{69} & \textbf{98} & 20 & 94 & \textbf{37} & \textbf{98} & 4 \\
    \rowcolor{tablegray}
    \texttt{place\_can\_basket} & \textbf{71} & \textbf{17} & 70 & 15 & 71 & \textbf{5} & \textbf{81} & 0 \\
    \texttt{place\_cans\_plasticbox} & \textbf{97} & \textbf{55} & 93 & 30 & 97 & \textbf{16} & \textbf{100} & 0 \\
    \rowcolor{tablegray}
    \texttt{place\_container\_plate} & 96 & \textbf{70} & 96 & 55 & \textbf{98} & \textbf{66} & 96 & 25 \\
    \texttt{place\_dual\_shoes} & \textbf{51} & 0 & 45 & 0 & 82 & \textbf{4} & \textbf{88} & 0 \\
    \rowcolor{tablegray}
    \texttt{place\_empty\_cup} & \textbf{100} & \textbf{63} & 97 & 28 & 100 & \textbf{39} & 100 & 17 \\
    \texttt{place\_fan} & 83 & \textbf{6} & \textbf{85} & 0 & 86 & \textbf{9} & \textbf{96} & 0 \\
    \rowcolor{tablegray}
    \texttt{place\_mouse\_pad} & 47 & \textbf{9} & \textbf{49} & 8 & \textbf{87} & \textbf{6} & 80 & 0 \\
    \texttt{place\_object\_basket} & 80 & \textbf{50} & \textbf{90} & 5 & 80 & \textbf{19} & \textbf{90} & 0 \\
    \rowcolor{tablegray}
    \texttt{place\_object\_scale} & 76 & \textbf{27} & \textbf{77} & 5 & 86 & \textbf{11} & \textbf{93} & 0 \\
    \texttt{place\_object\_stand} & \textbf{92} & \textbf{71} & 90 & 38 & 88 & \textbf{19} & \textbf{98} & 0 \\
    \rowcolor{tablegray}
    \texttt{place\_phone\_stand} & \textbf{79} & \textbf{27} & 75 & 3 & \textbf{87} & \textbf{9} & 84 & 0 \\
    \texttt{place\_shoe} & \textbf{99} & \textbf{71} & 96 & 30 & 97 & \textbf{26} & \textbf{99} & 13 \\
    \rowcolor{tablegray}
    \texttt{press\_stapler} & \textbf{99} & \textbf{74} & 98 & 70 & 93 & \textbf{47} & \textbf{98} & 0 \\
    \texttt{put\_bottles\_dustbin} & \textbf{62} & \textbf{30} & 45 & 3 & \textbf{79} & \textbf{3} & 75 & 0 \\
    \rowcolor{tablegray}
    \texttt{put\_object\_cabinet} & 43 & \textbf{27} & \textbf{47} & 0 & \textbf{73} & \textbf{6} & 46 & 0 \\
    \texttt{rotate\_qrcode} & \textbf{67} & \textbf{8} & 64 & 0 & 79 & \textbf{24} & \textbf{86} & 4 \\
    \rowcolor{tablegray}
    \texttt{scan\_object} & 45 & 27 & \textbf{53} & \textbf{28} & 86 & \textbf{12} & \textbf{90} & 0 \\
    \texttt{shake\_bottle} & 91 & 96 & \textbf{93} & \textbf{98} & 99 & \textbf{90} & \textbf{100} & 46 \\
    \rowcolor{tablegray}
    \texttt{shake\_bottle\_horizontally} & 94 & 96 & 94 & \textbf{100} & 99 & \textbf{88} & 99 & 29 \\
    \texttt{stack\_blocks\_three} & \textbf{91} & \textbf{27} & 89 & 0 & \textbf{98} & \textbf{4} & 82 & 0 \\
    \rowcolor{tablegray}
    \texttt{stack\_blocks\_two} & \textbf{96} & \textbf{79} & 95 & 0 & 100 & \textbf{7} & 100 & 0 \\
    \texttt{stack\_bowls\_three} & \textbf{83} & \textbf{65} & 74 & 18 & 79 & \textbf{14} & \textbf{86} & 0 \\
    \rowcolor{tablegray}
    \texttt{stack\_bowls\_two} & 96 & \textbf{80} & \textbf{97} & 43 & 95 & \textbf{59} & \textbf{96} & 13 \\
    \texttt{stamp\_seal} & \textbf{91} & \textbf{15} & 86 & 3 & \textbf{91} & \textbf{4} & 85 & 0 \\
    \rowcolor{tablegray}
    \texttt{turn\_switch} & \textbf{71} & \textbf{46} & 64 & 38 & 44 & 9 & \textbf{61} & 9 \\
    \midrule
    \rowcolor{tableblue}
    \textbf{Avg.} & \textbf{80.32} & \textbf{46.92} & \textbf{79.10} & \textbf{21.80} & \textbf{88.08} & \textbf{26.54} & \textbf{89.58} & \textbf{9.76} \\
    \bottomrule
  \end{tabular}
\end{table*}

% ---------------------------------------------------------------------------------------------
\begin{table*}[!htbp]
  \centering
  \caption{\textbf{Per-task main simulation results on RoboTwin~2.0.} Success rates (\%) across $50$ tasks under \textbf{clean2clean} (\textbf{c2c}) and \textbf{clean2random} (\textbf{c2r}) evaluation, corresponding to \cref{tab:sim}. Models are trained on $200$ clean demonstrations per task, and each \textbf{c2r} entry is evaluated on $40$ randomized episodes. For each backbone and setting, the higher score between the baseline and \textbf{+GRIP} is in \textbf{bold}.}
  \label{tab:suppl_main}
  \scriptsize
  \setlength{\tabcolsep}{3.4pt}
  \renewcommand{\arraystretch}{1.04}
  \begin{tabular}{l cc >{\columncolor{tableblue}}c>{\columncolor{tableblue}}c cc >{\columncolor{tableblue}}c>{\columncolor{tableblue}}c cc >{\columncolor{tableblue}}c>{\columncolor{tableblue}}c}
    \toprule
    \multirow{3}{*}{\textbf{Task}} & \multicolumn{4}{c}{\textbf{Motus}} & \multicolumn{4}{c}{\textbf{LingBot-VA}} & \multicolumn{4}{c}{\textbf{Fast-WAM}} \\
    \cmidrule(lr){2-5} \cmidrule(lr){6-9} \cmidrule(lr){10-13}
    & \multicolumn{2}{c}{\textbf{Baseline}} & \multicolumn{2}{c}{\textbf{+ GRIP}} & \multicolumn{2}{c}{\textbf{Baseline}} & \multicolumn{2}{c}{\textbf{+ GRIP}} & \multicolumn{2}{c}{\textbf{Baseline}} & \multicolumn{2}{c}{\textbf{+ GRIP}} \\
    \cmidrule(lr){2-3} \cmidrule(lr){4-5} \cmidrule(lr){6-7} \cmidrule(lr){8-9} \cmidrule(lr){10-11} \cmidrule(lr){12-13}
    & \textbf{c2c} & \textbf{c2r} & \textbf{c2c} & \textbf{c2r} & \textbf{c2c} & \textbf{c2r} & \textbf{c2c} & \textbf{c2r} & \textbf{c2c} & \textbf{c2r} & \textbf{c2c} & \textbf{c2r} \\
    \midrule
    \texttt{adjust\_bottle} & 87.50 & \textbf{67.50} & 87.50 & 45.00 & \textbf{87.50} & 70.00 & 80.00 & \textbf{90.00} & \textbf{95.00} & 0.00 & 60.00 & \textbf{17.50} \\
    \texttt{beat\_block\_hammer} & 57.50 & \textbf{65.00} & \textbf{80.00} & 35.00 & \textbf{75.00} & 17.50 & 62.50 & \textbf{67.50} & 45.00 & 0.00 & \textbf{87.50} & \textbf{20.00} \\
    \texttt{blocks\_ranking\_rgb} & 95.00 & \textbf{62.50} & 95.00 & 60.00 & 85.00 & 0.00 & \textbf{95.00} & \textbf{7.50} & \textbf{92.50} & 0.00 & 42.50 & \textbf{2.50} \\
    \texttt{blocks\_ranking\_size} & \textbf{60.00} & 22.50 & 57.50 & \textbf{30.00} & \textbf{87.50} & 0.00 & 77.50 & \textbf{5.00} & 65.00 & 0.00 & \textbf{97.50} & \textbf{7.50} \\
    \texttt{click\_alarmclock} & 100.00 & 95.00 & 100.00 & \textbf{100.00} & 90.00 & \textbf{97.50} & \textbf{100.00} & 77.50 & 100.00 & \textbf{60.00} & 100.00 & 7.50 \\
    \texttt{click\_bell} & 100.00 & 92.50 & 100.00 & \textbf{100.00} & 100.00 & \textbf{100.00} & 100.00 & 87.50 & \textbf{100.00} & \textbf{5.00} & 75.00 & 2.50 \\
    \texttt{dump\_bin\_bigbin} & 87.50 & \textbf{55.00} & \textbf{95.00} & 32.50 & 97.50 & 32.50 & \textbf{100.00} & \textbf{60.00} & 87.50 & 0.00 & \textbf{90.00} & \textbf{10.00} \\
    \texttt{grab\_roller} & 95.00 & 62.50 & 95.00 & \textbf{67.50} & \textbf{100.00} & \textbf{85.00} & 97.50 & 82.50 & \textbf{92.50} & 0.00 & 87.50 & \textbf{22.50} \\
    \texttt{handover\_block} & \textbf{90.00} & \textbf{32.50} & 85.00 & 2.50 & 80.00 & 0.00 & \textbf{82.50} & \textbf{22.50} & \textbf{57.50} & 0.00 & 50.00 & 0.00 \\
    \texttt{handover\_mic} & 60.00 & 27.50 & \textbf{85.00} & \textbf{82.50} & \textbf{92.50} & 22.50 & 42.50 & \textbf{42.50} & 85.00 & 0.00 & \textbf{97.50} & \textbf{2.50} \\
    \addlinespace[2pt]
    \texttt{hanging\_mug} & \textbf{30.00} & \textbf{15.00} & 25.00 & 12.50 & 40.00 & 10.00 & 40.00 & \textbf{27.50} & \textbf{20.00} & 0.00 & 17.50 & 0.00 \\
    \texttt{lift\_pot} & 97.50 & 35.00 & 97.50 & \textbf{62.50} & \textbf{87.50} & 5.00 & 67.50 & \textbf{82.50} & 65.00 & 0.00 & \textbf{67.50} & 0.00 \\
    \texttt{move\_can\_pot} & \textbf{35.00} & 0.00 & 32.50 & \textbf{35.00} & \textbf{85.00} & 7.50 & 82.50 & \textbf{47.50} & 40.00 & 0.00 & \textbf{72.50} & 0.00 \\
    \texttt{move\_pillbottle\_pad} & 80.00 & \textbf{52.50} & 80.00 & 40.00 & \textbf{75.00} & 12.50 & 60.00 & \textbf{60.00} & 50.00 & 0.00 & \textbf{62.50} & \textbf{5.00} \\
    \texttt{move\_playingcard\_away} & 100.00 & 62.50 & 100.00 & \textbf{80.00} & 90.00 & \textbf{40.00} & \textbf{100.00} & 32.50 & \textbf{97.50} & 0.00 & 87.50 & \textbf{12.50} \\
    \texttt{move\_stapler\_pad} & \textbf{45.00} & 2.50 & 40.00 & \textbf{25.00} & 70.00 & \textbf{20.00} & \textbf{82.50} & 17.50 & 37.50 & 0.00 & \textbf{72.50} & 0.00 \\
    \texttt{open\_laptop} & \textbf{85.00} & 55.00 & 75.00 & \textbf{60.00} & 65.00 & \textbf{85.00} & \textbf{77.50} & 82.50 & \textbf{87.50} & 0.00 & 60.00 & \textbf{12.50} \\
    \texttt{open\_microwave} & 82.50 & \textbf{15.00} & 82.50 & 2.50 & 60.00 & 20.00 & \textbf{82.50} & \textbf{60.00} & 40.00 & 0.00 & \textbf{80.00} & \textbf{7.50} \\
    \texttt{pick\_diverse\_bottles} & 80.00 & \textbf{75.00} & \textbf{82.50} & 60.00 & \textbf{82.50} & 50.00 & 77.50 & \textbf{52.50} & 75.00 & 0.00 & \textbf{95.00} & \textbf{17.50} \\
    \texttt{pick\_dual\_bottles} & \textbf{100.00} & 72.50 & 97.50 & \textbf{97.50} & 97.50 & 72.50 & 97.50 & \textbf{77.50} & 95.00 & 0.00 & \textbf{97.50} & \textbf{40.00} \\
    \addlinespace[2pt]
    \texttt{place\_a2b\_left} & \textbf{67.50} & 10.00 & 65.00 & \textbf{50.00} & \textbf{67.50} & \textbf{37.50} & 60.00 & 17.50 & 52.50 & 0.00 & \textbf{62.50} & \textbf{2.50} \\
    \texttt{place\_a2b\_right} & 65.00 & 12.50 & \textbf{67.50} & \textbf{60.00} & 47.50 & \textbf{40.00} & \textbf{77.50} & 20.00 & 70.00 & 0.00 & \textbf{85.00} & \textbf{5.00} \\
    \texttt{place\_bread\_basket} & 82.50 & 57.50 & \textbf{85.00} & \textbf{72.50} & 60.00 & 35.00 & \textbf{75.00} & \textbf{40.00} & 82.50 & 0.00 & \textbf{92.50} & \textbf{45.00} \\
    \texttt{place\_bread\_skillet} & 82.50 & 65.00 & \textbf{85.00} & \textbf{75.00} & 75.00 & 27.50 & \textbf{82.50} & \textbf{52.50} & 87.50 & 0.00 & \textbf{97.50} & \textbf{35.00} \\
    \texttt{place\_burger\_fries} & 92.50 & 32.50 & \textbf{97.50} & \textbf{95.00} & \textbf{92.50} & \textbf{60.00} & 80.00 & 32.50 & \textbf{90.00} & 0.00 & 50.00 & \textbf{20.00} \\
    \texttt{place\_can\_basket} & 75.00 & 40.00 & \textbf{80.00} & \textbf{70.00} & 70.00 & \textbf{15.00} & \textbf{100.00} & 12.50 & \textbf{52.50} & 0.00 & 50.00 & \textbf{15.00} \\
    \texttt{place\_cans\_plasticbox} & 85.00 & 50.00 & \textbf{95.00} & \textbf{62.50} & 95.00 & 2.50 & 95.00 & \textbf{10.00} & 87.50 & 0.00 & \textbf{100.00} & \textbf{30.00} \\
    \texttt{place\_container\_plate} & 95.00 & 67.50 & \textbf{100.00} & 67.50 & \textbf{97.50} & 85.00 & 92.50 & \textbf{92.50} & \textbf{95.00} & 0.00 & 10.00 & 0.00 \\
    \texttt{place\_dual\_shoes} & 12.50 & 0.00 & \textbf{42.50} & \textbf{2.50} & 82.50 & 2.50 & \textbf{87.50} & \textbf{15.00} & 25.00 & 0.00 & \textbf{90.00} & 0.00 \\
    \texttt{place\_empty\_cup} & 97.50 & 47.50 & 97.50 & \textbf{85.00} & 60.00 & 45.00 & \textbf{92.50} & \textbf{60.00} & \textbf{75.00} & 0.00 & 47.50 & \textbf{27.50} \\
    \addlinespace[2pt]
    \texttt{place\_fan} & 45.00 & 10.00 & \textbf{50.00} & \textbf{35.00} & \textbf{65.00} & 22.50 & 50.00 & 22.50 & \textbf{50.00} & 0.00 & 40.00 & 0.00 \\
    \texttt{place\_mouse\_pad} & 40.00 & 7.50 & 40.00 & \textbf{30.00} & \textbf{75.00} & \textbf{20.00} & 62.50 & 10.00 & 52.50 & 0.00 & \textbf{82.50} & \textbf{7.50} \\
    \texttt{place\_object\_basket} & 82.50 & 47.50 & \textbf{97.50} & \textbf{65.00} & 60.00 & \textbf{42.50} & \textbf{65.00} & 37.50 & \textbf{75.00} & 0.00 & 60.00 & \textbf{5.00} \\
    \texttt{place\_object\_scale} & \textbf{77.50} & 17.50 & 65.00 & \textbf{57.50} & \textbf{85.00} & 25.00 & 75.00 & \textbf{30.00} & 80.00 & 0.00 & \textbf{100.00} & \textbf{5.00} \\
    \texttt{place\_object\_stand} & \textbf{95.00} & 72.50 & 87.50 & \textbf{90.00} & 80.00 & \textbf{67.50} & \textbf{87.50} & 37.50 & \textbf{92.50} & 0.00 & 62.50 & \textbf{37.50} \\
    \texttt{place\_phone\_stand} & \textbf{72.50} & 30.00 & 65.00 & \textbf{60.00} & \textbf{85.00} & 25.00 & 60.00 & \textbf{32.50} & 47.50 & 0.00 & \textbf{82.50} & \textbf{2.50} \\
    \texttt{place\_shoe} & \textbf{92.50} & 72.50 & 90.00 & \textbf{77.50} & \textbf{95.00} & \textbf{55.00} & 80.00 & 42.50 & 77.50 & 0.00 & \textbf{92.50} & \textbf{30.00} \\
    \texttt{press\_stapler} & \textbf{95.00} & 67.50 & 92.50 & \textbf{90.00} & 92.50 & \textbf{92.50} & \textbf{97.50} & 37.50 & \textbf{90.00} & 0.00 & 75.00 & 0.00 \\
    \texttt{put\_bottles\_dustbin} & 50.00 & 12.50 & \textbf{60.00} & \textbf{62.50} & \textbf{77.50} & \textbf{35.00} & 62.50 & 10.00 & \textbf{75.00} & 0.00 & 65.00 & \textbf{2.50} \\
    \texttt{put\_object\_cabinet} & 70.00 & 20.00 & \textbf{72.50} & 20.00 & 32.50 & 7.50 & \textbf{67.50} & \textbf{40.00} & 35.00 & 0.00 & \textbf{42.50} & 0.00 \\
    \addlinespace[2pt]
    \texttt{rotate\_qrcode} & 40.00 & 0.00 & \textbf{60.00} & \textbf{47.50} & \textbf{77.50} & 42.50 & 62.50 & \textbf{52.50} & 52.50 & 0.00 & \textbf{85.00} & 0.00 \\
    \texttt{scan\_object} & \textbf{95.00} & 40.00 & 92.50 & \textbf{70.00} & \textbf{85.00} & \textbf{42.50} & 77.50 & 40.00 & 62.50 & 0.00 & \textbf{100.00} & \textbf{27.50} \\
    \texttt{shake\_bottle} & 100.00 & \textbf{97.50} & 100.00 & 90.00 & 87.50 & \textbf{100.00} & \textbf{100.00} & 97.50 & 100.00 & 5.00 & 100.00 & \textbf{37.50} \\
    \texttt{shake\_bottle\_horizontally} & 100.00 & 97.50 & 100.00 & 97.50 & 97.50 & \textbf{97.50} & \textbf{100.00} & 95.00 & \textbf{100.00} & 5.00 & 75.00 & \textbf{30.00} \\
    \texttt{stack\_blocks\_three} & \textbf{92.50} & \textbf{60.00} & 72.50 & 17.50 & \textbf{97.50} & 0.00 & 92.50 & \textbf{5.00} & 62.50 & 0.00 & \textbf{97.50} & 0.00 \\
    \texttt{stack\_blocks\_two} & 100.00 & \textbf{87.50} & 100.00 & 12.50 & 90.00 & 0.00 & \textbf{100.00} & \textbf{22.50} & \textbf{100.00} & 0.00 & 85.00 & 0.00 \\
    \texttt{stack\_bowls\_three} & \textbf{80.00} & 57.50 & 77.50 & \textbf{60.00} & 77.50 & \textbf{15.00} & 77.50 & 2.50 & 62.50 & 0.00 & \textbf{90.00} & \textbf{17.50} \\
    \texttt{stack\_bowls\_two} & 92.50 & \textbf{85.00} & \textbf{100.00} & 82.50 & 95.00 & 5.00 & \textbf{100.00} & \textbf{17.50} & \textbf{97.50} & 0.00 & 65.00 & \textbf{27.50} \\
    \texttt{stamp\_seal} & \textbf{92.50} & 27.50 & 70.00 & \textbf{42.50} & \textbf{90.00} & \textbf{47.50} & 70.00 & 35.00 & \textbf{72.50} & 0.00 & 67.50 & \textbf{2.50} \\
    \texttt{turn\_switch} & 75.00 & 35.00 & \textbf{82.50} & \textbf{65.00} & 42.50 & \textbf{47.50} & \textbf{75.00} & 35.00 & 67.50 & 0.00 & \textbf{75.00} & \textbf{37.50} \\
    \midrule
    \rowcolor{tablegray}
    \textbf{Avg.} & \textbf{78.20} & \textbf{45.90} & \textbf{79.65} & \textbf{56.85} & \textbf{79.65} & \textbf{37.75} & \textbf{80.20} & \textbf{42.75} & \textbf{71.95} & \textbf{1.50} & \textbf{74.55} & \textbf{12.75} \\
    \bottomrule
  \end{tabular}
\end{table*}

\section{Detailed Real-World Results} \label{sec:suppl_real}
\Cref{tab:real} provides the exact success counts underlying the real-world results in \cref{fig:real}, and \cref{fig:real_scene} shows the task setups. The platform, demonstrations, execution, and evaluation protocol are described in \cref{sec:suppl_real_setup}.

\begin{table}[!htbp]
  \centering
  \caption{\textbf{Real-world results} on a dual-arm AgileX PiperX robot. Each entry is the number of successes out of $10$ trials; the final row reports the average success rate across the four tasks.}
  \label{tab:real}
  \small
  \setlength{\tabcolsep}{6pt}
  \renewcommand{\arraystretch}{1.12}
  \begin{tabular}{l cccc cccc}
    \toprule
    & \multicolumn{4}{c}{\textbf{Target only}} & \multicolumn{4}{c}{\textbf{With distractors}} \\
    \cmidrule(lr){2-5} \cmidrule(lr){6-9}
    Task & Fast-WAM & +GRIP & Motus & +GRIP & Fast-WAM & +GRIP & Motus & +GRIP \\
    \midrule
    \texttt{stack\_blocks\_two}    & 2/10 & 6/10 & 5/10 & \textbf{8/10}  & 1/10 & \textbf{6/10} & 2/10 & 5/10 \\
    \texttt{place\_mouse\_pad}     & 4/10 & 7/10 & 7/10 & \textbf{10/10} & 2/10 & 4/10 & 5/10 & \textbf{8/10} \\
    \texttt{pick\_dual\_bottles}   & 1/10 & 5/10 & 4/10 & \textbf{8/10}  & 0/10 & 3/10 & 1/10 & \textbf{6/10} \\
    \texttt{move\_pillbottle\_pad} & 5/10 & 7/10 & 6/10 & \textbf{9/10}  & 2/10 & 5/10 & \textbf{6/10} & \textbf{6/10} \\
    \midrule
    Avg. (\%) & 30.0 & 62.5 & 55.0 & \textbf{87.5} & 12.5 & 45.0 & 35.0 & \textbf{62.5} \\
    \bottomrule
  \end{tabular}
\end{table}

\begin{suppfloat}{figure}
\centering
\includegraphics[width=\textwidth]{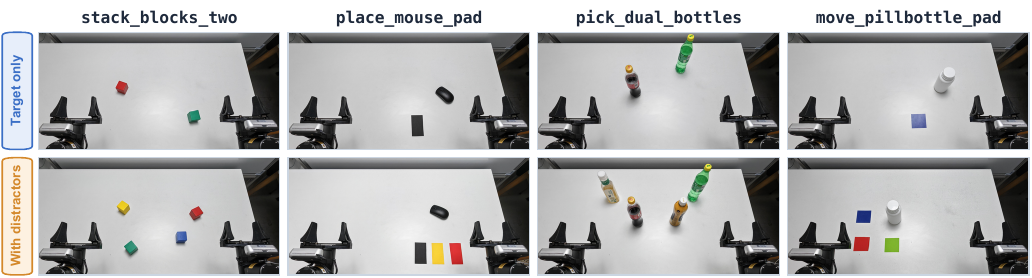}
\caption{\textbf{Real-world task setups.} The four manipulation tasks on the dual-arm AgileX PiperX robot, shown in target-only scenes (top) and scenes with distractors (bottom).}
\label{fig:real_scene}
\end{suppfloat}

\subsection{Setup and Evaluation Protocol} \label{sec:suppl_real_setup}

\paragraph{Platform.}
Real-world experiments use a dual-arm AgileX PiPER-X platform.
Each arm has six rotational joints with a spherical wrist and a parallel gripper (opening range $0$--$100$\,mm), a payload of $1.5$\,kg, a working radius of about $669$\,mm, and a repeatability of $\pm0.1$\,mm; both arms are commanded and read out over CAN buses, and embedded controllers track the position targets.
An overhead camera observes the shared workspace, and two wrist cameras observe the regions near the grippers; these three views form the onboard observation $o_t$.
Consistent with simulation, states and actions are expressed in EEF space, with $[p,q,g]$ ($3$D position, quaternion, and gripper opening) per arm, giving a $16$-dimensional vector for the two arms.

\paragraph{Data and fine-tuning.}
We collect $50$ demonstrations for each of four tasks, \texttt{stack\_blocks\_two}, \texttt{place\_mouse\_pad}, \texttt{pick\_dual\_bottles}, and \texttt{move\_pillbottle\_pad} ($200$ in total), using leader--follower teleoperation and trajectory replay.
All demonstrations contain only the task objects; distractors appear only at evaluation.
For both GRIP and the baselines, the video expert is frozen and only the action expert is fine-tuned with $\mathcal{L}_{\text{act}}$ on the same demonstrations for $5$ epochs, with a batch size of $64$ and a learning rate of $2\times10^{-5}$.

\paragraph{Execution.}
The policy predicts EEF action chunks of $16$ steps for Motus and $32$ steps for Fast-WAM, with consecutive targets spaced $0.1$\,s apart, by integrating the learned velocity from noise ($\tau=1$) to clean actions ($\tau=0$) in $10$ Euler steps.
Actions are executed from a queue, and a new chunk is inferred in the background from the latest observation before the queue is exhausted.
To keep consecutive chunks consistent, we apply inference-time real-time chunking (RTC)~\citep{black2025rtc} without retraining.
Given the inference latency $\ell$, the not-yet-executed actions of the previous chunk serve as a prefix with weights equal to $1$ for the first $d=\lceil \ell/0.1\,\mathrm{s}\rceil$ steps, which are executed during inference, decaying to $0$ at an execution horizon of half the chunk ($8$ steps for Motus and $16$ for Fast-WAM), and $0$ afterward; each chunk is thus executed for its first half before the next one takes over.
At each denoising step, the weighted error between this prefix and the estimated clean actions $\hat a_{0|\tau}=a_\tau-\tau\,\hat v_\tau$ corrects the velocity before the Euler update, while the video branch is left unguided.
The first $d$ steps of the returned chunk are discarded, and the remainder is merged into the queue; the first chunk is generated without a prefix.
Finally, consecutive $10$\,Hz EEF waypoints are linearly interpolated in position and gripper opening, $p(s)=p_0+s\,(p_1-p_0)$ for $s\in(0,1]$, and spherically interpolated (slerp) in orientation, and the resulting targets are sent to the arms at $30$\,Hz.
This interpolation only densifies the determined waypoints and does not affect inference or chunk blending.

\begin{suppfloat}{table}
\centering
\caption{\textbf{Real-robot setup and evaluation protocol.}}
\label{tab:real_protocol}
\small
\renewcommand{\arraystretch}{1.15}
\begin{tabular}{@{}p{0.29\textwidth}p{0.66\textwidth}@{}}
\toprule
Setting & Specification \\
\midrule
Robot & Dual-arm AgileX PiPER-X; $6$-DoF arms with parallel grippers; one overhead and two wrist cameras. \\
Tasks & Single-arm: \texttt{place\_mouse\_pad}, \texttt{move\_pillbottle\_pad}; bimanual: \texttt{stack\_blocks\_two}, \texttt{pick\_dual\_bottles} (\cref{fig:real_scene}). \\
Demonstrations & $50$ per task ($200$ in total), collected via teleoperation and trajectory replay; target objects only; shared by all methods. \\
Fine-tuning & Frozen video expert; action expert fine-tuned with $\mathcal{L}_{\text{act}}$ for $5$ epochs; batch size $64$; learning rate $2\times10^{-5}$. \\
Action chunk & $16$ (Motus) or $32$ (Fast-WAM) EEF steps spaced $0.1$\,s apart; $10$ Euler denoising steps. \\
Image inputs & Head view $320{\times}240$ (Motus) or $320{\times}256$ (Fast-WAM) and wrist views $160{\times}120$ or $160{\times}128$, stitched into a $320{\times}384$ canvas (Motus pads $12$ pixels at the top and bottom). \\
RTC & Inference-time only; delay $d=\lceil \ell/0.1\,\mathrm{s}\rceil$; execution horizon of half the chunk ($8$ for Motus, $16$ for Fast-WAM). \\
Interpolation & $10$\,Hz waypoints to $30$\,Hz commands; linear for position and gripper, slerp for orientation. \\
Trial design & $10$ trials per task, method, and setting (target only and with distractors), from distinct initial object poses matched across methods. \\
Distractors & Task-irrelevant objects placed in the workspace at evaluation only (\cref{fig:real_scene}). \\
Success criteria & Judged by a human observer; a trial succeeds if the instructed task is completed and is terminated as a failure if no progress toward completion is observed for more than $1$\,min. \\
Inference hardware & A single NVIDIA RTX 4090 (24\,GB). \\
\bottomrule
\end{tabular}
\end{suppfloat}

\subsection{Qualitative Real-World Comparisons} \label{sec:suppl_real_cases}
\Cref{fig:suppl_bottles,fig:suppl_pillbottle,fig:suppl_blocks,fig:suppl_mousepad} compare Motus with and without GRIP on four real-world tasks.
For each method, frames 1--8 follow a separate recording from left to right across two rows. Keyframes are selected independently to show the main execution stages; timestamps refer to clip time, and the recordings differ in viewpoint and duration.
The examples illustrate representative execution behaviors and are not paired trials or execution-speed comparisons.

\begin{suppfloat}{figure}
\centering
\includegraphics[page=1,width=0.72\textwidth]{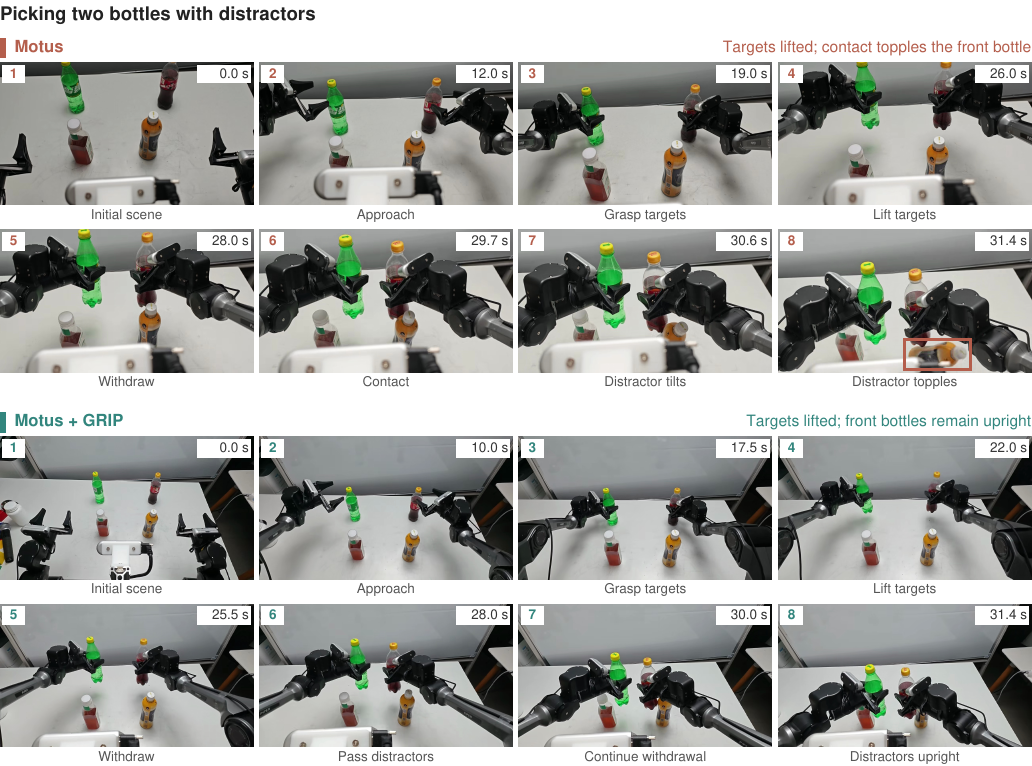}
\caption{\textbf{Picking two bottles with distractors.} Instruction: ``Simultaneously grasp and lift the dark drink bottle with logo and the medium green bottle with capped neck.'' Both policies grasp and lift the two target bottles. In the Motus recording, the carried cola bottle contacts the orange distractor during withdrawal, knocking it over (red box). With GRIP, both distractors remain upright.}
\label{fig:suppl_bottles}
\end{suppfloat}

\begin{suppfloat}{figure}
\centering
\includegraphics[page=2,width=0.72\textwidth]{Figs/real_cases_appendix.pdf}
\caption{\textbf{Moving a pill bottle to a pad.} Instruction: ``Move the white bottle with screw-on lid onto the blue pad using the left arm.'' Motus approaches the bottle with an off-center gripper and does not lift it within the recording. With GRIP, the bottle is grasped, lifted, and moved onto the blue pad. The final frame shows the bottle at the pad with the gripper still around it.}
\label{fig:suppl_pillbottle}
\end{suppfloat}

\begin{suppfloat}{figure}
\centering
\includegraphics[page=3,width=0.72\textwidth]{Figs/real_cases_appendix.pdf}
\caption{\textbf{Stacking two blocks.} Instruction: ``Place red block and blue block in the center, then stack blue block above red block.'' In the Motus recording, the gripper withdraws without the red block, which remains on the table. With GRIP, the red block is repositioned before the blue block is lifted, aligned, placed on top, and released.}
\label{fig:suppl_blocks}
\end{suppfloat}

\begin{suppfloat}{figure}
\centering
\includegraphics[width=0.72\textwidth]{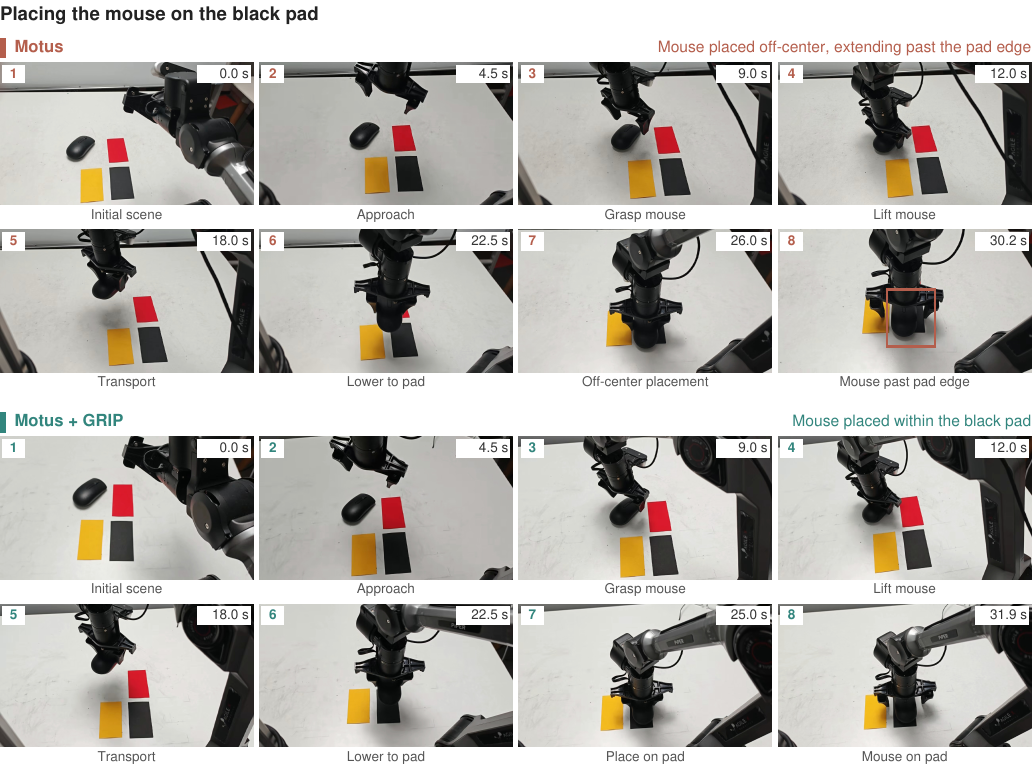}
\caption{\textbf{Placing the mouse on the black pad.} Instruction: ``Using the right arm, pick the plastic mouse with smooth texture and position it on Black colored mat.'' Both policies grasp the mouse and carry it to the pads. Motus places it off-center, with the mouse extending past the edge of the black pad (red box). With GRIP, the mouse is placed within the black pad.}
\label{fig:suppl_mousepad}
\end{suppfloat}

% Full clean2random component ablations
\section{Detailed Component Ablations} \label{sec:suppl_ablation}
\Cref{tab:ablation_motus,tab:ablation_fastwam} report the full task-level results for the \emph{clean2random} ablations in \cref{sec:ablation}. All averages are unweighted means over the same $50$ tasks, and the changes in \cref{fig:ablation} are computed against the GRIP column.

\paragraph{Variant definitions.}
Each variant removes only the named component and keeps all other components and settings of full GRIP:
\begin{enumerate}[label=(\arabic*),leftmargin=*,itemsep=1pt,topsep=2pt]
    \item \emph{w/o global view} predicts onboard-view futures instead of the global-view target.
    \item \emph{w/o semantic grounding} removes the object annotations and the object weights $M_o$.
    \item \emph{w/o motion--action grounding} removes the projected arm skeleton and the arm weights $M_a$.
    \item \emph{w/o ROI weighting} keeps the grounded targets but applies uniform weights in the future-prediction loss.
\end{enumerate}

\begin{table*}[!htbp]
\centering
\caption{\textbf{Motus ablations on RoboTwin~2.0 (clean2random).} Success rates (\%) on all $50$ tasks. Each ablation removes one component from full GRIP. Bold marks the best nonzero result in each row, including ties; Avg. is the unweighted task mean.}
\label{tab:ablation_motus}
\begingroup
\fontsize{8}{9.4}\selectfont
\setlength{\tabcolsep}{3pt}
\renewcommand{\arraystretch}{1.04}
\begin{tabular*}{\textwidth}{@{\extracolsep{\fill}}lrrrrrr@{}}
\toprule
Task & Baseline & GRIP & \shortstack{w/o global\\view} & \shortstack{w/o semantic\\grounding} & \shortstack{w/o motion--\\action} & w/o ROI \\
\midrule
\texttt{adjust\_bottle} & \textbf{67.5} & 45.0 & 55.0 & \textbf{67.5} & 37.5 & 55.0 \\
\texttt{beat\_block\_hammer} & \textbf{65.0} & 35.0 & 57.5 & 45.0 & 22.5 & 42.5 \\
\texttt{blocks\_ranking\_rgb} & \textbf{62.5} & 60.0 & \textbf{62.5} & 15.0 & 52.5 & 52.5 \\
\texttt{blocks\_ranking\_size} & 22.5 & \textbf{30.0} & 20.0 & 10.0 & 27.5 & 27.5 \\
\texttt{click\_alarmclock} & 95.0 & \textbf{100.0} & 90.0 & \textbf{100.0} & 97.5 & 92.5 \\
\texttt{click\_bell} & 92.5 & \textbf{100.0} & 97.5 & \textbf{100.0} & \textbf{100.0} & 92.5 \\
\texttt{dump\_bin\_bigbin} & \textbf{55.0} & 32.5 & 45.0 & \textbf{55.0} & 25.0 & 37.5 \\
\texttt{grab\_roller} & 62.5 & 67.5 & 62.5 & \textbf{80.0} & 42.5 & 57.5 \\
\texttt{handover\_block} & \textbf{32.5} & 2.5 & 17.5 & 30.0 & 0.0 & 7.5 \\
\texttt{handover\_mic} & 27.5 & \textbf{82.5} & 57.5 & \textbf{82.5} & 52.5 & 65.0 \\
\texttt{hanging\_mug} & 15.0 & 12.5 & 5.0 & \textbf{22.5} & 7.5 & 7.5 \\
\texttt{lift\_pot} & 35.0 & 62.5 & 37.5 & \textbf{65.0} & 32.5 & 42.5 \\
\texttt{move\_can\_pot} & 0.0 & 35.0 & 12.5 & 25.0 & \textbf{40.0} & 32.5 \\
\texttt{move\_pillbottle\_pad} & \textbf{52.5} & 40.0 & 37.5 & 47.5 & 45.0 & 30.0 \\
\texttt{move\_playingcard\_away} & 62.5 & 80.0 & 62.5 & 80.0 & \textbf{85.0} & 65.0 \\
\texttt{move\_stapler\_pad} & 2.5 & 25.0 & 12.5 & 25.0 & \textbf{30.0} & 15.0 \\
\texttt{open\_laptop} & 55.0 & 60.0 & 62.5 & \textbf{80.0} & 42.5 & 42.5 \\
\texttt{open\_microwave} & 15.0 & 2.5 & 7.5 & \textbf{22.5} & 2.5 & 2.5 \\
\texttt{pick\_diverse\_bottles} & \textbf{75.0} & 60.0 & 70.0 & 60.0 & 42.5 & 52.5 \\
\texttt{pick\_dual\_bottles} & 72.5 & \textbf{97.5} & 82.5 & 95.0 & 77.5 & 77.5 \\
\texttt{place\_a2b\_left} & 10.0 & 50.0 & 27.5 & 30.0 & \textbf{57.5} & 47.5 \\
\texttt{place\_a2b\_right} & 12.5 & 60.0 & 27.5 & 32.5 & \textbf{62.5} & 52.5 \\
\texttt{place\_bread\_basket} & 57.5 & 72.5 & 62.5 & \textbf{85.0} & 80.0 & 67.5 \\
\texttt{place\_bread\_skillet} & 65.0 & 75.0 & 67.5 & 80.0 & \textbf{82.5} & 62.5 \\
\texttt{place\_burger\_fries} & 32.5 & \textbf{95.0} & 67.5 & 82.5 & 77.5 & 80.0 \\
\texttt{place\_can\_basket} & 40.0 & 70.0 & 50.0 & \textbf{75.0} & \textbf{75.0} & 57.5 \\
\texttt{place\_cans\_plasticbox} & 50.0 & 62.5 & 47.5 & \textbf{65.0} & 42.5 & 52.5 \\
\texttt{place\_container\_plate} & 67.5 & 67.5 & 77.5 & \textbf{87.5} & 77.5 & 55.0 \\
\texttt{place\_dual\_shoes} & 0.0 & 2.5 & 7.5 & \textbf{12.5} & 2.5 & 0.0 \\
\texttt{place\_empty\_cup} & 47.5 & 85.0 & 62.5 & 85.0 & \textbf{92.5} & 52.5 \\
\texttt{place\_fan} & 10.0 & 35.0 & 22.5 & \textbf{40.0} & 22.5 & 17.5 \\
\texttt{place\_mouse\_pad} & 7.5 & 30.0 & 17.5 & 32.5 & \textbf{37.5} & 17.5 \\
\texttt{place\_object\_basket} & 47.5 & \textbf{65.0} & 52.5 & 62.5 & 45.0 & 52.5 \\
\texttt{place\_object\_scale} & 17.5 & \textbf{57.5} & 42.5 & 50.0 & \textbf{57.5} & 35.0 \\
\texttt{place\_object\_stand} & 72.5 & 90.0 & 75.0 & 85.0 & \textbf{92.5} & 65.0 \\
\texttt{place\_phone\_stand} & 30.0 & \textbf{60.0} & 42.5 & 55.0 & 37.5 & 30.0 \\
\texttt{place\_shoe} & 72.5 & \textbf{77.5} & 72.5 & \textbf{77.5} & 57.5 & 52.5 \\
\texttt{press\_stapler} & 67.5 & 90.0 & 77.5 & \textbf{97.5} & \textbf{97.5} & 62.5 \\
\texttt{put\_bottles\_dustbin} & 12.5 & \textbf{62.5} & 37.5 & 55.0 & \textbf{62.5} & 50.0 \\
\texttt{put\_object\_cabinet} & \textbf{20.0} & \textbf{20.0} & 12.5 & \textbf{20.0} & 10.0 & 17.5 \\
\texttt{rotate\_qrcode} & 0.0 & \textbf{47.5} & 25.0 & 37.5 & 32.5 & 30.0 \\
\texttt{scan\_object} & 40.0 & \textbf{70.0} & 50.0 & 67.5 & 42.5 & 42.5 \\
\texttt{shake\_bottle} & \textbf{97.5} & 90.0 & 87.5 & \textbf{97.5} & 77.5 & 90.0 \\
\texttt{shake\_bottle\_horizontally} & \textbf{97.5} & \textbf{97.5} & 87.5 & \textbf{97.5} & 77.5 & 92.5 \\
\texttt{stack\_blocks\_three} & \textbf{60.0} & 17.5 & 27.5 & 10.0 & 15.0 & 12.5 \\
\texttt{stack\_blocks\_two} & \textbf{87.5} & 12.5 & 52.5 & 12.5 & 20.0 & 7.5 \\
\texttt{stack\_bowls\_three} & 57.5 & 60.0 & 52.5 & \textbf{70.0} & 42.5 & 32.5 \\
\texttt{stack\_bowls\_two} & 85.0 & 82.5 & 70.0 & \textbf{95.0} & 67.5 & 52.5 \\
\texttt{stamp\_seal} & 27.5 & \textbf{42.5} & 37.5 & 35.0 & 32.5 & 22.5 \\
\texttt{turn\_switch} & 35.0 & 65.0 & 57.5 & \textbf{77.5} & 67.5 & 47.5 \\
\midrule
\rowcolor{tablegray}
Avg. & 45.90 & 56.85 & 49.05 & \textbf{58.35} & 50.15 & 45.10 \\
\bottomrule
\end{tabular*}
\endgroup
\end{table*}

\begin{table*}[!htbp]
\centering
\caption{\textbf{Fast-WAM ablations on RoboTwin~2.0 (clean2random).} Success rates (\%) on all $50$ tasks. Each ablation removes one component from full GRIP. Bold marks the best nonzero result in each row, including ties; Avg. is the unweighted task mean.}
\label{tab:ablation_fastwam}
\begingroup
\fontsize{8}{9.4}\selectfont
\setlength{\tabcolsep}{3pt}
\renewcommand{\arraystretch}{1.04}
\begin{tabular*}{\textwidth}{@{\extracolsep{\fill}}lrrrrrr@{}}
\toprule
Task & Baseline & GRIP & \shortstack{w/o global\\view} & \shortstack{w/o semantic\\grounding} & \shortstack{w/o motion--\\action} & w/o ROI \\
\midrule
\texttt{adjust\_bottle} & 0.0 & 17.5 & \textbf{25.0} & 10.0 & 10.0 & 10.0 \\
\texttt{beat\_block\_hammer} & 0.0 & 20.0 & \textbf{22.5} & 10.0 & 7.5 & 7.5 \\
\texttt{blocks\_ranking\_rgb} & 0.0 & \textbf{2.5} & \textbf{2.5} & 0.0 & \textbf{2.5} & \textbf{2.5} \\
\texttt{blocks\_ranking\_size} & 0.0 & \textbf{7.5} & 5.0 & 0.0 & 5.0 & 2.5 \\
\texttt{click\_alarmclock} & \textbf{60.0} & 7.5 & 15.0 & 10.0 & 20.0 & 2.5 \\
\texttt{click\_bell} & 5.0 & 2.5 & 7.5 & 5.0 & \textbf{10.0} & 0.0 \\
\texttt{dump\_bin\_bigbin} & 0.0 & \textbf{10.0} & 7.5 & 5.0 & 2.5 & 7.5 \\
\texttt{grab\_roller} & 0.0 & 22.5 & \textbf{27.5} & 15.0 & 10.0 & 12.5 \\
\texttt{handover\_block} & 0.0 & 0.0 & 0.0 & 0.0 & 0.0 & 0.0 \\
\texttt{handover\_mic} & 0.0 & 2.5 & \textbf{5.0} & 2.5 & 0.0 & 0.0 \\
\texttt{hanging\_mug} & 0.0 & 0.0 & 0.0 & 0.0 & 0.0 & 0.0 \\
\texttt{lift\_pot} & 0.0 & 0.0 & \textbf{2.5} & 0.0 & 0.0 & 0.0 \\
\texttt{move\_can\_pot} & 0.0 & 0.0 & 0.0 & 0.0 & \textbf{2.5} & 0.0 \\
\texttt{move\_pillbottle\_pad} & 0.0 & 5.0 & \textbf{10.0} & 2.5 & 5.0 & 2.5 \\
\texttt{move\_playingcard\_away} & 0.0 & 12.5 & \textbf{17.5} & 5.0 & 15.0 & 10.0 \\
\texttt{move\_stapler\_pad} & 0.0 & 0.0 & \textbf{2.5} & 0.0 & 0.0 & 0.0 \\
\texttt{open\_laptop} & 0.0 & 12.5 & \textbf{25.0} & 7.5 & 5.0 & 5.0 \\
\texttt{open\_microwave} & 0.0 & 7.5 & \textbf{12.5} & 5.0 & 2.5 & 2.5 \\
\texttt{pick\_diverse\_bottles} & 0.0 & 17.5 & \textbf{27.5} & 7.5 & 10.0 & 10.0 \\
\texttt{pick\_dual\_bottles} & 0.0 & 40.0 & \textbf{50.0} & 25.0 & 20.0 & 27.5 \\
\texttt{place\_a2b\_left} & 0.0 & \textbf{2.5} & 0.0 & 0.0 & \textbf{2.5} & \textbf{2.5} \\
\texttt{place\_a2b\_right} & 0.0 & \textbf{5.0} & 2.5 & 0.0 & \textbf{5.0} & 2.5 \\
\texttt{place\_bread\_basket} & 0.0 & 45.0 & \textbf{50.0} & 20.0 & 42.5 & 35.0 \\
\texttt{place\_bread\_skillet} & 0.0 & 35.0 & \textbf{40.0} & 15.0 & 32.5 & 22.5 \\
\texttt{place\_burger\_fries} & 0.0 & 20.0 & \textbf{22.5} & 7.5 & 10.0 & 15.0 \\
\texttt{place\_can\_basket} & 0.0 & 15.0 & \textbf{20.0} & 5.0 & 17.5 & 10.0 \\
\texttt{place\_cans\_plasticbox} & 0.0 & \textbf{30.0} & 27.5 & 15.0 & 15.0 & 20.0 \\
\texttt{place\_container\_plate} & 0.0 & 0.0 & \textbf{2.5} & 0.0 & \textbf{2.5} & 0.0 \\
\texttt{place\_dual\_shoes} & 0.0 & 0.0 & 0.0 & 0.0 & 0.0 & 0.0 \\
\texttt{place\_empty\_cup} & 0.0 & 27.5 & \textbf{32.5} & 15.0 & 25.0 & 10.0 \\
\texttt{place\_fan} & 0.0 & 0.0 & \textbf{2.5} & 0.0 & 0.0 & 0.0 \\
\texttt{place\_mouse\_pad} & 0.0 & 7.5 & \textbf{12.5} & 2.5 & 10.0 & 5.0 \\
\texttt{place\_object\_basket} & 0.0 & \textbf{5.0} & 2.5 & 0.0 & 0.0 & 2.5 \\
\texttt{place\_object\_scale} & 0.0 & 5.0 & \textbf{7.5} & 2.5 & 5.0 & 0.0 \\
\texttt{place\_object\_stand} & 0.0 & 37.5 & \textbf{42.5} & 12.5 & 35.0 & 17.5 \\
\texttt{place\_phone\_stand} & 0.0 & 2.5 & \textbf{5.0} & 0.0 & 0.0 & 0.0 \\
\texttt{place\_shoe} & 0.0 & 30.0 & \textbf{35.0} & 12.5 & 17.5 & 12.5 \\
\texttt{press\_stapler} & 0.0 & 0.0 & \textbf{7.5} & 0.0 & 5.0 & 0.0 \\
\texttt{put\_bottles\_dustbin} & 0.0 & 2.5 & \textbf{5.0} & 0.0 & 2.5 & 2.5 \\
\texttt{put\_object\_cabinet} & 0.0 & 0.0 & 0.0 & 0.0 & 0.0 & 0.0 \\
\texttt{rotate\_qrcode} & 0.0 & 0.0 & \textbf{5.0} & 0.0 & 0.0 & 0.0 \\
\texttt{scan\_object} & 0.0 & \textbf{27.5} & 22.5 & 12.5 & 7.5 & 10.0 \\
\texttt{shake\_bottle} & 5.0 & 37.5 & \textbf{47.5} & 27.5 & 20.0 & 32.5 \\
\texttt{shake\_bottle\_horizontally} & 5.0 & 30.0 & \textbf{42.5} & 20.0 & 12.5 & 25.0 \\
\texttt{stack\_blocks\_three} & 0.0 & 0.0 & 0.0 & 0.0 & 0.0 & 0.0 \\
\texttt{stack\_blocks\_two} & 0.0 & 0.0 & 0.0 & 0.0 & 0.0 & 0.0 \\
\texttt{stack\_bowls\_three} & 0.0 & 17.5 & \textbf{20.0} & 10.0 & 7.5 & 5.0 \\
\texttt{stack\_bowls\_two} & 0.0 & 27.5 & \textbf{30.0} & 17.5 & 20.0 & 10.0 \\
\texttt{stamp\_seal} & 0.0 & 2.5 & \textbf{5.0} & 0.0 & 0.0 & 0.0 \\
\texttt{turn\_switch} & 0.0 & 37.5 & \textbf{50.0} & 22.5 & 27.5 & 15.0 \\
\midrule
\rowcolor{tablegray}
Avg. & 1.50 & 12.75 & \textbf{16.10} & 6.55 & 9.00 & 7.15 \\
\bottomrule
\end{tabular*}
\endgroup
\end{table*}

% Task partition accompanying the fixed A/B/C aggregates in Fig. 6.
\section{Task Types for Ablation Analysis}
\label{sec:task_types}
\Cref{tab:task_types} specifies the partition used in \cref{fig:ablation}: \textbf{A, spatial alignment} (19 tasks), \textbf{B, target identification} (12), and \textbf{C, motion process} (19).
These author-defined groups emphasize one demand per task and are not official RoboTwin categories.
Demands overlap: two-block stacking is assigned to alignment, whereas three-block stacking emphasizes color-conditioned ordering; both require accurate placement.
The group averages describe this partition rather than isolate individual capabilities; its sensitivity to ambiguous assignments is analyzed below.
Objectives follow the \href{https://robotwin-platform.github.io/doc/tasks/}{official task documentation}.
\Cref{fig:task_scenes_A,fig:task_scenes_B,fig:task_scenes_C} show matched initial frames from the official Aloha-AgileX head-camera demonstrations. These clean-scene illustrations are not our clean2random evaluation rollouts.

\paragraph{Task partition sensitivity.}
Nine tasks plausibly fit a second type: \texttt{stack\_blocks\_two} (A$\to$B), \texttt{stack\_blocks\_three} (B$\to$A), \texttt{place\_dual\_shoes} (A$\to$C), \texttt{adjust\_bottle} (A$\to$C), \texttt{move\_playingcard\_away} (A$\to$B), \texttt{pick\_diverse\_bottles} (B$\to$C), \texttt{place\_bread\_basket} (B$\to$C), \texttt{put\_bottles\_dustbin} (B$\to$C), and \texttt{place\_object\_basket} (B$\to$C).
We enumerate all $2^9-1=511$ alternative partitions obtained by reassigning any nonempty subset of these tasks and record, for each type, whether the matched component removal still causes the largest drop.
The correspondence holds in all $511$ partitions for Motus on A and C and for Fast-WAM on A and B, in $77\%$ for Motus on B, where removing the global view is a close runner-up ($-10.0$ \vs $-10.2$), and in $50\%$ for Fast-WAM on C, where removing semantic grounding is a close runner-up ($-7.2$ \vs $-7.8$).

\begin{table}[!ht]
\centering
\caption{\textbf{Complete task partition used in the ablation analysis.} Each task appears once. The focus column explains the assignment without excluding other task demands. Scene IDs link to the initial-scene galleries.}
\label{tab:task_types}
\begingroup
\fontsize{8}{8.5}\selectfont
\setlength{\tabcolsep}{4pt}
\renewcommand{\arraystretch}{1.04}
\begin{tabular}{@{}lll@{}}
\toprule
Scene & Task & Focus of the assignment \\
\midrule
\multicolumn{3}{@{}l}{\textbf{A: Spatial alignment (19 tasks)}} \\
A01 & \texttt{adjust\_bottle} & Upright bottle pose and grasp orientation \\
A02 & \texttt{click\_alarmclock} & Contact at the top-center button \\
A03 & \texttt{click\_bell} & Contact at the bell center \\
A04 & \texttt{move\_can\_pot} & Placement relative to the pot \\
A05 & \texttt{move\_pillbottle\_pad} & Bottle placement within the pad \\
A06 & \texttt{move\_playingcard\_away} & Outward displacement relative to the table \\
A07 & \texttt{place\_container\_plate} & Container placement on the plate \\
A08 & \texttt{place\_dual\_shoes} & Shoe placement and target orientation \\
A09 & \texttt{place\_empty\_cup} & Cup placement on the coaster \\
A10 & \texttt{place\_fan} & Placement and orientation toward the robot \\
A11 & \texttt{place\_object\_scale} & Object placement on the scale \\
A12 & \texttt{place\_object\_stand} & Object placement on the support \\
A13 & \texttt{place\_phone\_stand} & Phone pose relative to the stand \\
A14 & \texttt{place\_shoe} & Shoe placement on the mat \\
A15 & \texttt{press\_stapler} & Contact location and pressing direction \\
A16 & \texttt{stack\_blocks\_two} & Alignment of the two fixed-color blocks \\
A17 & \texttt{stack\_bowls\_three} & Alignment across three bowl layers \\
A18 & \texttt{stack\_bowls\_two} & Alignment of bowl centers \\
A19 & \texttt{turn\_switch} & Contact location and actuation direction \\
\midrule
\multicolumn{3}{@{}l}{\textbf{B: Target identification (12 tasks)}} \\
B01 & \texttt{blocks\_ranking\_rgb} & Color identity and prescribed ordering \\
B02 & \texttt{blocks\_ranking\_size} & Size identity and prescribed ordering \\
B03 & \texttt{move\_stapler\_pad} & Identification of the target mat \\
B04 & \texttt{pick\_diverse\_bottles} & Distinct bottle identities and arm roles \\
B05 & \texttt{place\_a2b\_left} & Object/reference roles and left relation \\
B06 & \texttt{place\_a2b\_right} & Object/reference roles and right relation \\
B07 & \texttt{place\_bread\_basket} & Coverage of the bread instances \\
B08 & \texttt{place\_mouse\_pad} & Identification of the target mat \\
B09 & \texttt{place\_object\_basket} & Identification of the instructed object \\
B10 & \texttt{put\_bottles\_dustbin} & Identification and coverage of bottle targets \\
B11 & \texttt{stack\_blocks\_three} & Color-conditioned three-block order \\
B12 & \texttt{stamp\_seal} & Identification of the specified-color mat \\
\midrule
\multicolumn{3}{@{}l}{\textbf{C: Motion process (19 tasks)}} \\
C01 & \texttt{beat\_block\_hammer} & Tool-use trajectory and striking direction \\
C02 & \texttt{dump\_bin\_bigbin} & Bin tilting and pouring trajectory \\
C03 & \texttt{grab\_roller} & Coordinated grasp with both arms \\
C04 & \texttt{handover\_block} & Transfer timing between the two grippers \\
C05 & \texttt{handover\_mic} & Transfer timing between the two grippers \\
C06 & \texttt{hanging\_mug} & Rotation, regrasping, and hanging sequence \\
C07 & \texttt{lift\_pot} & Synchronized lifting with both arms \\
C08 & \texttt{open\_laptop} & Motion along the lid hinge \\
C09 & \texttt{open\_microwave} & Motion along the door hinge \\
C10 & \texttt{pick\_dual\_bottles} & Simultaneous grasping with both arms \\
C11 & \texttt{place\_bread\_skillet} & Holding the skillet while placing bread \\
C12 & \texttt{place\_burger\_fries} & Coordinated manipulation of both foods \\
C13 & \texttt{place\_can\_basket} & Can placement followed by basket lifting \\
C14 & \texttt{place\_cans\_plasticbox} & Coordinated transport and placement of cans \\
C15 & \texttt{put\_object\_cabinet} & Drawer opening coordinated with insertion \\
C16 & \texttt{rotate\_qrcode} & Rotation to expose the code face \\
C17 & \texttt{scan\_object} & Scanner-object coordination across arms \\
C18 & \texttt{shake\_bottle} & Repeated shaking while maintaining the grasp \\
C19 & \texttt{shake\_bottle\_horizontally} & Horizontal posture and repeated shaking \\
\bottomrule
\end{tabular}
\endgroup
\end{table}
\clearpage
\begin{suppfloat}{figure}
\centering
\includegraphics[width=\textwidth,height=0.8\textheight,keepaspectratio]{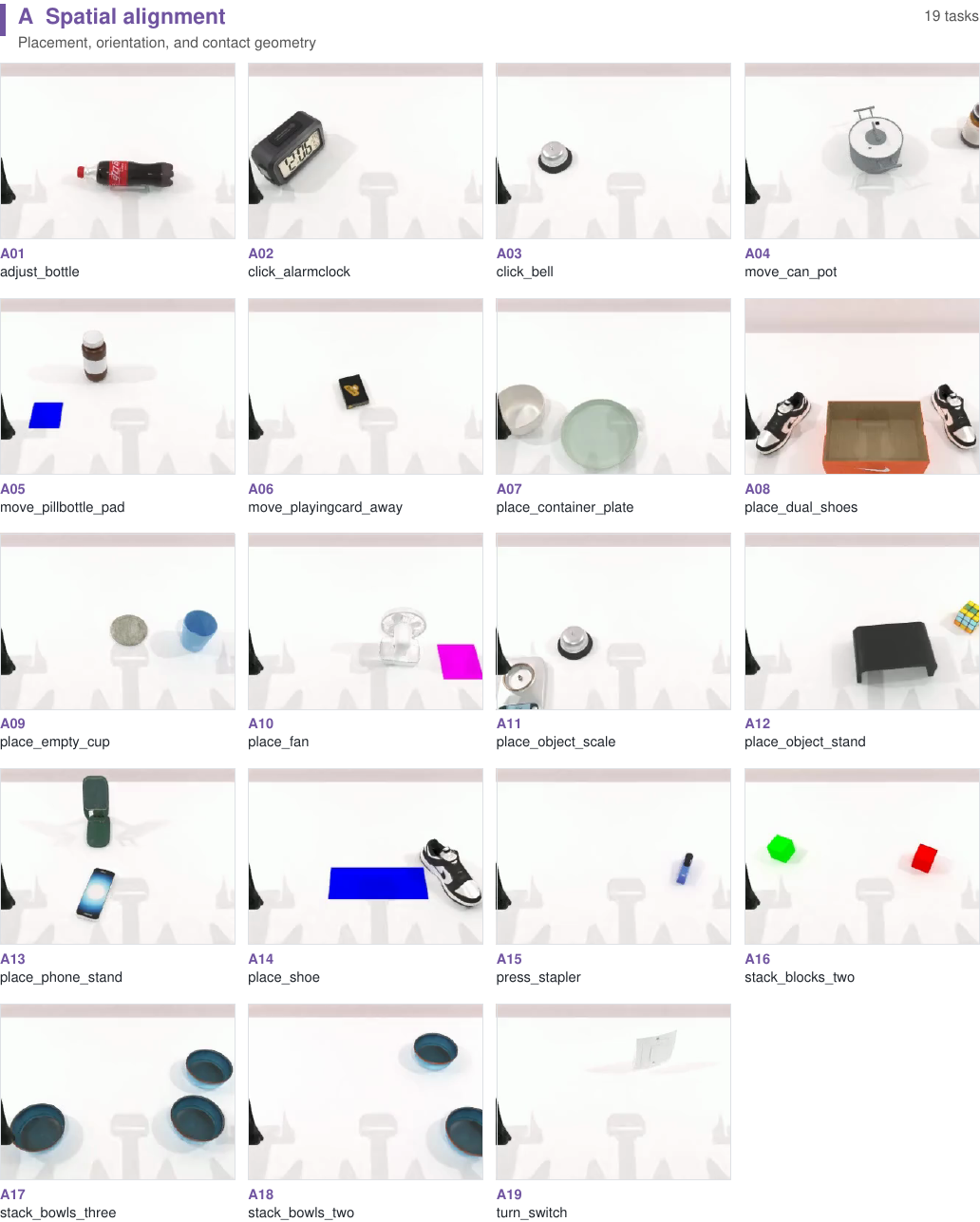}
\caption{\textbf{Initial scenes for type A: spatial alignment.} Frames are taken from the official \href{https://robotwin-platform.github.io/doc/tasks/}{RoboTwin task demonstrations} (Aloha-AgileX, head camera, clean scenes). IDs correspond to \cref{tab:task_types}; colors match \cref{fig:ablation}. These scenes illustrate task objects and layouts, not the outcomes of the evaluated policies.}
\label{fig:task_scenes_A}
\end{suppfloat}
\begin{suppfloat}{figure}
\centering
\includegraphics[width=\textwidth,height=0.8\textheight,keepaspectratio]{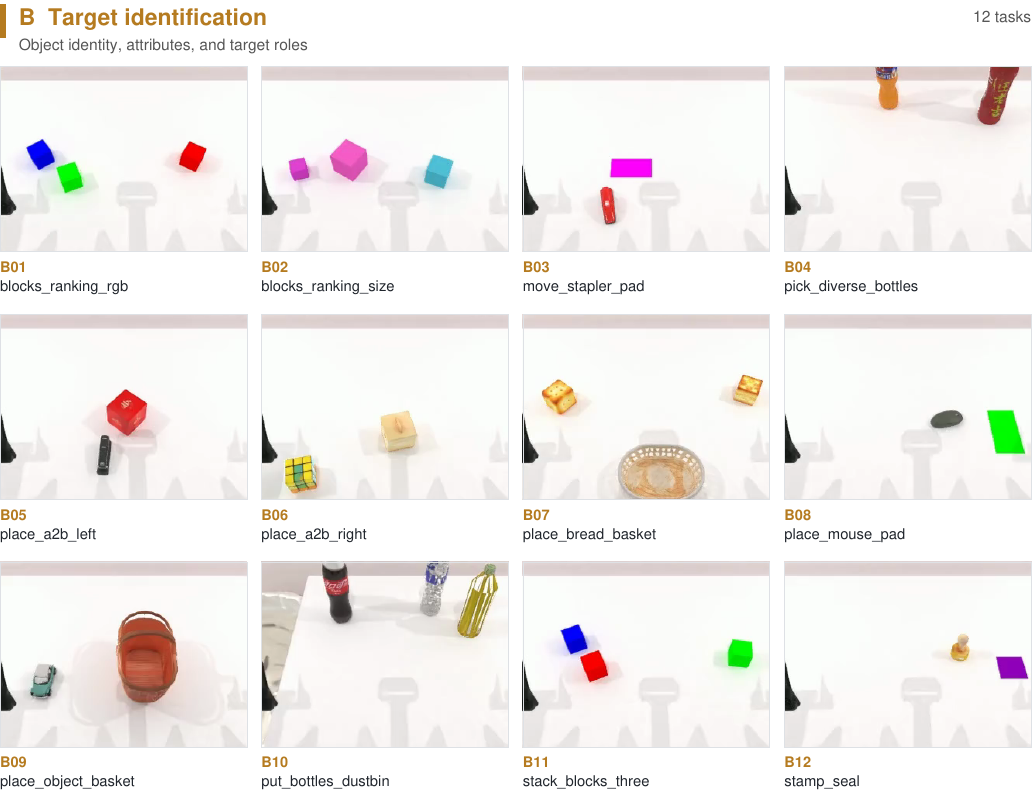}
\caption{\textbf{Initial scenes for type B: target identification.} Frames are taken from the official \href{https://robotwin-platform.github.io/doc/tasks/}{RoboTwin task demonstrations} (Aloha-AgileX, head camera, clean scenes). IDs correspond to \cref{tab:task_types}; colors match \cref{fig:ablation}. These scenes illustrate task objects and layouts, not the outcomes of the evaluated policies.}
\label{fig:task_scenes_B}
\end{suppfloat}
\begin{suppfloat}{figure}
\centering
\includegraphics[width=\textwidth,height=0.8\textheight,keepaspectratio]{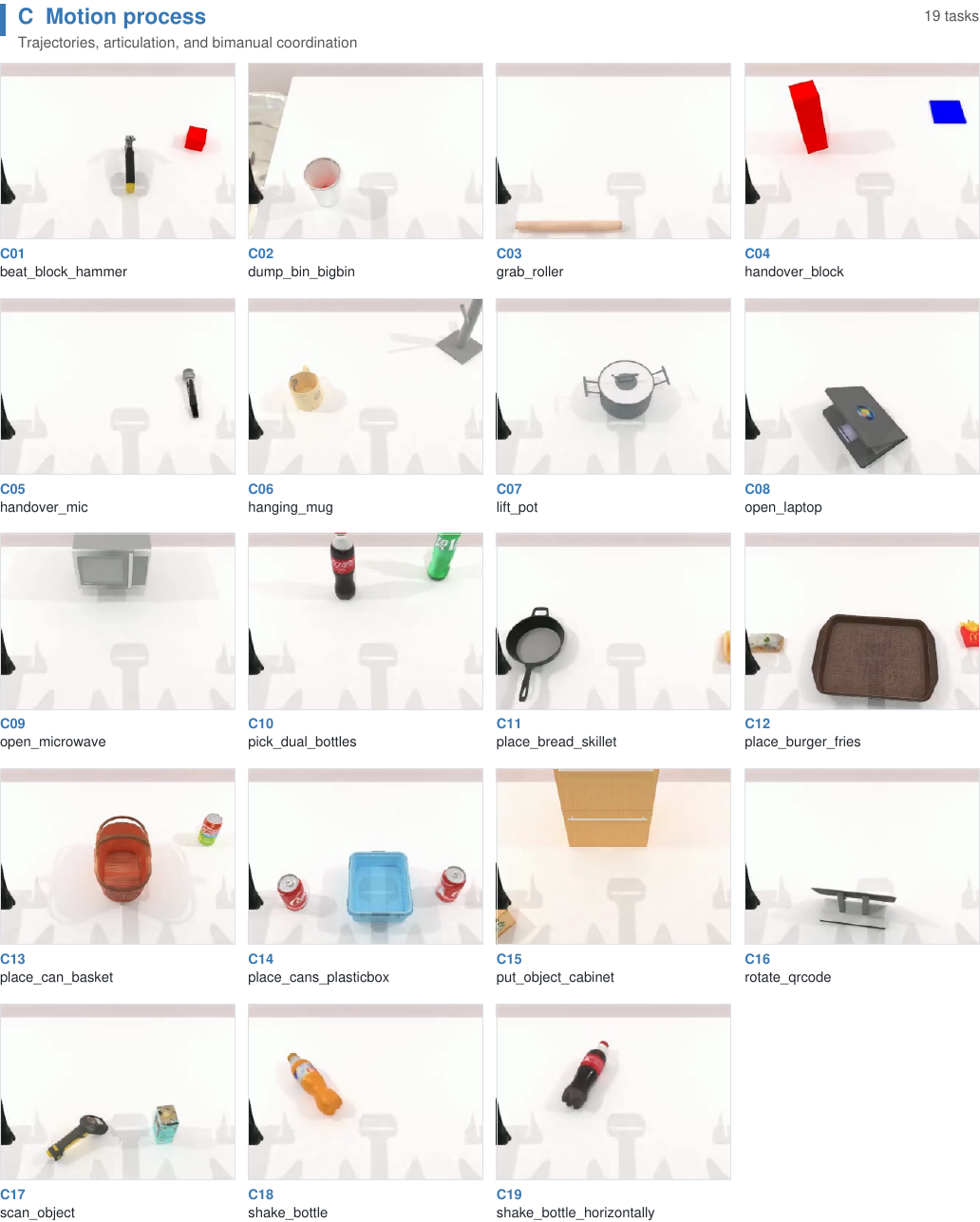}
\caption{\textbf{Initial scenes for type C: motion process.} Frames are taken from the official \href{https://robotwin-platform.github.io/doc/tasks/}{RoboTwin task demonstrations} (Aloha-AgileX, head camera, clean scenes). IDs correspond to \cref{tab:task_types}; colors match \cref{fig:ablation}. These scenes illustrate task objects and layouts, not the outcomes of the evaluated policies.}
\label{fig:task_scenes_C}
\end{suppfloat}

\section{Additional Predicted-Future Comparisons}
\label{sec:suppl_pred_cases}
We inspect selected native video-expert outputs from paired RoboTwin~2.0 rollouts with matching initial object poses, aligned by action index.
GRIP predicts a grounded global view; Motus predicts onboard views.
For readability, we select nonconsecutive key frames and omit severely blurred transition frames; the images retain their original generated appearance and cues.
Timestamps refer to playback time in the comparison videos rather than robot wall-clock time.
These selected examples illustrate predictive representations and do not isolate the effect of an individual GRIP component.

\begin{suppfloat}{figure}
\centering
\includegraphics[page=1,width=0.88\textwidth]{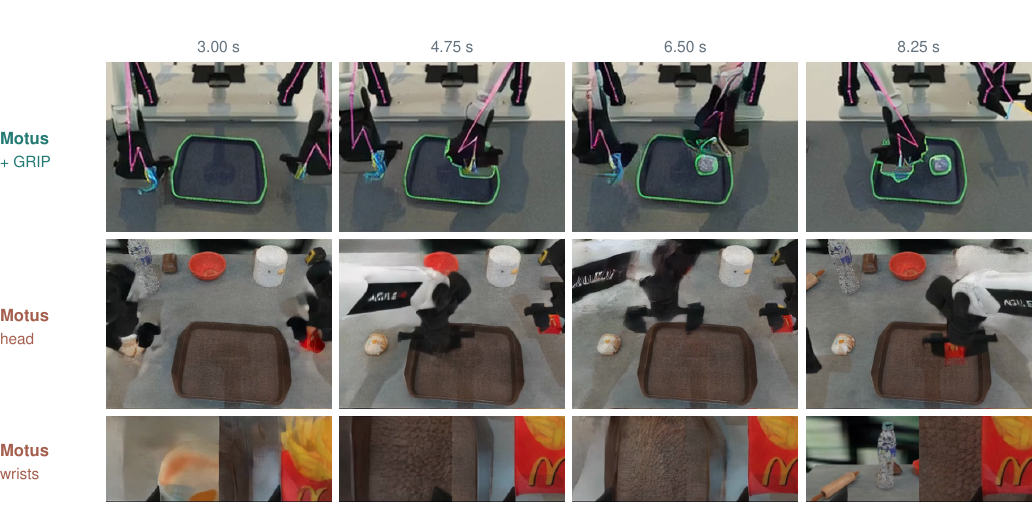}
\caption{\textbf{Food placement.} In these selected prediction frames, Motus keeps the burger beside the tray as its gripper moves inward. GRIP depicts an object-shaped region moving toward the tray. The first row is a fixed crop of the GRIP global prediction; the remaining rows show the Motus head and both wrist predictions. Generated appearance and grounding artifacts are retained.}
\label{fig:suppl_pred_food}
\end{suppfloat}
\begin{suppfloat}{figure}
\centering
\includegraphics[page=2,width=0.88\textwidth]{Figs/predicted_cases_appendix.pdf}
\caption{\textbf{Object scanning.} GRIP depicts a box-shaped region near one gripper and the tool near the other. The target box is less clearly represented in the corresponding Motus head prediction. Both wrist views are retained. GRIP's background mismatch and imperfect generated cues are visible; these frames are not evidence of uniformly higher reconstruction fidelity.}
\label{fig:suppl_pred_scan}
\end{suppfloat}
\begin{suppfloat}{figure}
\centering
\includegraphics[page=3,width=0.88\textwidth]{Figs/predicted_cases_appendix.pdf}
\caption{\textbf{Microphone handover.} Selected predictions show the lifted object and the arm-convergence phase. The cropped GRIP global view places the object and both grippers in a common region; the Motus head and wrist predictions provide local views of the same action indices. Original shape changes and generated cues are retained.}
\label{fig:suppl_pred_mic}
\end{suppfloat}
\begin{suppfloat}{figure}
\centering
\includegraphics[page=4,width=0.88\textwidth]{Figs/predicted_cases_appendix.pdf}
\caption{\textbf{Shoe placement: full prediction views.} The rows show the uncropped GRIP global prediction and the Motus head and wrist predictions corresponding to \cref{fig:pred_video}. Generated appearance and grounding cues are retained; Motus images have no added annotations.}
\label{fig:suppl_pred_shoes}
\end{suppfloat}

% red marks for items to fill in or verify; change to \providecommand{\checkme}[1]{#1} before submission
\providecommand{\checkme}[1]{{\color{red}#1}}
\clearpage
\section{Experimental Details}
\label{sec:exp_details}

\subsection{Simulation Protocols}
The diagnostic study (\cref{sec:protocol}) and the main experiments (\cref{sec:exp_setup}) use separate RoboTwin~2.0 protocols, summarized in \cref{tab:protocol_details}.

\paragraph{Diagnostic study.}
Each task uses $500$ training episodes. In the \emph{ID} (random2random) setting, models are trained on randomized episodes; in the \emph{OOD} (clean2random) setting, they are trained on clean episodes.
All models are evaluated on the same $100$ held-out randomized episodes per task, which are disjoint from the training episodes and aligned across models, so that every model faces identical initial states.

\paragraph{Main experiments.}
Each of the $50$ tasks uses $200$ clean demonstrations for training, and models are evaluated on $40$ episodes per task in each setting: randomized episodes for \emph{clean2random} and clean episodes for \emph{clean2clean}, aligned across methods.
On LIBERO-PRO, models are trained on $1{,}693$ demonstrations covering the $40$ tasks of the four LIBERO suites ($29$ to $50$ per task) and evaluated on $20$ episodes per task under each perturbation type, \ie, $800$ episodes per perturbation.

\begin{suppfloat}{table}
\centering
\caption{\textbf{Simulation training and evaluation protocols.} The diagnostic study and the main experiments use different training sets and evaluation episodes.}
\label{tab:protocol_details}
\small
\renewcommand{\arraystretch}{1.15}
\begin{tabular}{@{}p{0.25\textwidth}p{0.70\textwidth}@{}}
\toprule
Setting & Specification \\
\midrule
\multicolumn{2}{@{}l}{\textit{Diagnostic study (\cref{sec:protocol}, \cref{tab:suppl_prestudy})}} \\
Training data & $50$ RoboTwin~2.0 tasks; $500$ episodes per task, randomized for ID (random2random) and clean for OOD (clean2random). \\
Evaluation & The same $100$ held-out randomized episodes per task for all models, disjoint from training and aligned across models. \\
\midrule
\multicolumn{2}{@{}l}{\textit{Main experiments (\cref{sec:exp_setup}, \cref{tab:sim,tab:suppl_main})}} \\
RoboTwin training & $50$ tasks; $200$ clean demonstrations per task, generated with the official RoboTwin~2.0 pipeline and kept only if their replay succeeds. \\
RoboTwin evaluation & $40$ episodes per task and setting (randomized for \emph{clean2random}, clean for \emph{clean2clean}), aligned across methods. \\
LIBERO training & $1{,}693$ demonstrations over $40$ tasks from four suites: Spatial ($432$), Object ($454$), Goal ($428$), and LIBERO-10 ($379$); $29$ to $50$ per task. \\
LIBERO-PRO evaluation & \emph{Position}, \emph{Object}, \emph{Environment}, and \emph{Semantic} perturbations, each evaluated separately over the same $40$ tasks; $20$ episodes per task and perturbation ($800$ per perturbation). \\
\bottomrule
\end{tabular}
\end{suppfloat}

\clearpage
\subsection{Model Training and GRIP Targets}
\Cref{tab:hyperparams} lists the training hyperparameters for each backbone together with the settings used to construct the GRIP targets.

\begin{suppfloat}{table}
\centering
\caption{\textbf{Training hyperparameters and GRIP target settings.} GRIP and its baseline share the backbone, initialization, training data, and all hyperparameters; only the future-prediction target and its spatial weighting differ.}
\label{tab:hyperparams}
\small
\renewcommand{\arraystretch}{1.12}
\setlength{\tabcolsep}{6pt}
\begin{tabular}{@{}lccc@{}}
\toprule
Hyperparameter & Motus & LingBot-VA & Fast-WAM \\
\midrule
Pretrained checkpoint
& Motus Stage 2$^{a}$
& LingBot-VA Base$^{b}$
& Fast-WAM$^{c}$ \\
Optimizer & AdamW & AdamW & AdamW \\
Learning rate
& $10^{-5}$ & $10^{-5}$ & $10^{-5}$ \\
LR schedule / warmup
& Linear / 200 & Constant / 200 & Cosine / 200 \\
Weight decay & 0.01 & 0.1 & 0.01 \\
Batch size (global) & 256 & 256 & 256 \\
Training steps (RoboTwin / LIBERO)
& 150k / 100k
& 150k / 100k
& 150k / 100k \\
Precision & BF16 & BF16 & BF16 \\
Image resolution ($h\times w$)
& $384\times320$ & $384\times320$ & $384\times320$ \\
Action horizon $H$
& 16 & $32^{d}$ & 32 \\
Future horizon $K$ (frames)
& 8 & $8^{d}$ & 8 \\
Future-loss weight $\lambda$ & 1.0 & 1.0 & 1.0 \\
Denoising steps at inference
& 10 & 10 & 10 \\
\midrule
\multicolumn{4}{@{}l}{\textit{GRIP targets (shared across backbones)}} \\
ROI weights & \multicolumn{3}{p{0.62\textwidth}}{Background $1$, task objects and arm links $2$, arm joints $3$, gripper tips $4$; pooled to the latent resolution and normalized to unit mean per sample.} \\
Grounding & \multicolumn{3}{p{0.62\textwidth}}{Entities identified with Qwen3.8-27B~\citep{qwen2026qwen38} and segmented with SAM~3.1~\citep{meta2026sam31}.} \\
Filtering & \multicolumn{3}{p{0.62\textwidth}}{$25$ of $10{,}000$ RoboTwin~2.0 and $9$ of $1{,}693$ LIBERO demonstrations discarded by the consistency check.} \\
\bottomrule
\end{tabular}
\par\smallskip
{\footnotesize\raggedright
$^{a}$\,\url{https://huggingface.co/motus-robotics/Motus}\\
$^{b}$\,\url{https://huggingface.co/robbyant/lingbot-va-base}\\
$^{c}$\,\url{https://huggingface.co/yuanty/fastwam}\\
$^{d}$\,For LingBot-VA, the initial chunk predicts $16$ actions and $4$ future frames; subsequent chunks predict $32$ actions and $8$ future frames. $K$ excludes the current conditioning frame.\par}
\end{suppfloat}

% \paragraph{Inference cost.}
% \Cref{tab:efficiency} reports the real-robot deployment
% cost on a single NVIDIA RTX 4090 (24\,GB).
% GRIP leaves each backbone's architecture and inference
% procedure unchanged, so its latency and memory remain
% close to those of the corresponding baseline.

% \begin{table}[!htbp]
% \centering
% \caption{\textbf{Real-robot inference cost} on a single
% RTX 4090 (24\,GB). Latency is measured per action
% chunk, delay is the latency in $10$\,Hz control steps,
% and success is the real-world average over both
% settings and four tasks (\%).}
% \label{tab:efficiency}
% \small
% \setlength{\tabcolsep}{8pt}
% \begin{tabular}{l cccc}
% \toprule
% \textbf{Method} & \textbf{Latency (ms)} & \textbf{Peak
% memory (GB)} & \textbf{Delay (steps)} & \textbf{Success
% (\%)} \\
% \midrule
% $\pi_{0.5}$~\citep{physicalintelligence2025pi05} & $79$
% & $14.67$ & $1$ & -- \\
% \midrule
% Fast-WAM~\citep{yuan2026fastwam} & $322$ & $15.70$ &
% $4$ & $21.25$ \\
% \quad + GRIP                      & $331$ & $15.70$ &
% $4$ & $53.75$ \\
% \midrule
% Motus~\citep{bi2025motus}         & $595$ & $21.94$ &
% $6$ & $45.00$ \\
% \quad + GRIP                      & $598$ & $22.33$ &
% $6$ & $\mathbf{75.00}$ \\
% \bottomrule
% \end{tabular}
% \end{table}

\end{document}